\documentclass[10pt,twocolumn,letterpaper]{article}

\usepackage[pagenumbers]{cvpr}

\usepackage{fontspec}
\usepackage{float}
\usepackage{needspace}
\usepackage{multirow}
\usepackage{microtype}
\AtBeginDocument{\raggedbottom}

\definecolor{cvprblue}{rgb}{0.21,0.49,0.74}
\usepackage[pagebackref,breaklinks,colorlinks,allcolors=cvprblue]{hyperref}

\title{BrepRevise: Agentic Mesh-to-B-rep Reconstruction\\
via 3D Feedback-Guided Surface Instance Refinement}

\author{%
  Zhiwei~Dong\textsuperscript{1}\qquad Hengji~Li\textsuperscript{1}\qquad Liangyu~Chen\textsuperscript{1}\qquad Qirui~Wang\textsuperscript{1}\qquad Yuanqi~Li\textsuperscript{1}\\[.15em]
  Xiang~Li\textsuperscript{1}\qquad Jie~Guo\textsuperscript{1}\qquad Wenping~Wang\textsuperscript{2}\qquad Yanwen~Guo\textsuperscript{1}\\[.42em]
  {\normalsize\textsuperscript{1}\,State Key Laboratory of Novel Software Technology, Nanjing University}\\
  {\normalsize\textsuperscript{2}\,Department of Computer Science and Engineering, Texas A\&M University}%
}
\hypersetup{pdftitle={BrepRevise: Agentic Mesh-to-B-rep Reconstruction via 3D Feedback-Guided Surface Instance Refinement},
  pdfauthor={Zhiwei Dong, Hengji Li, Liangyu Chen, Qirui Wang, Yuanqi Li, Xiang Li, Jie Guo, Wenping Wang, Yanwen Guo}}

\makeatletter
\patchcmd{\@maketitle}{\vskip .375in}{\vskip .06in}{}{}
\patchcmd{\@maketitle}{\vspace*{12pt}}{\vspace*{2pt}}{}{}
\patchcmd{\@maketitle}{\vspace*{24pt}}{\vspace*{12pt}}{}{}
\g@addto@macro\@maketitle{%
  \begingroup
    \centering
    \begin{minipage}{\textwidth}
      \centering
      \captionsetup{type=figure,labelfont=bf}
      \noindent\includegraphics[
        trim=129bp 184bp 155bp 52bp,
        clip,
        width=\textwidth,
        keepaspectratio
      ]{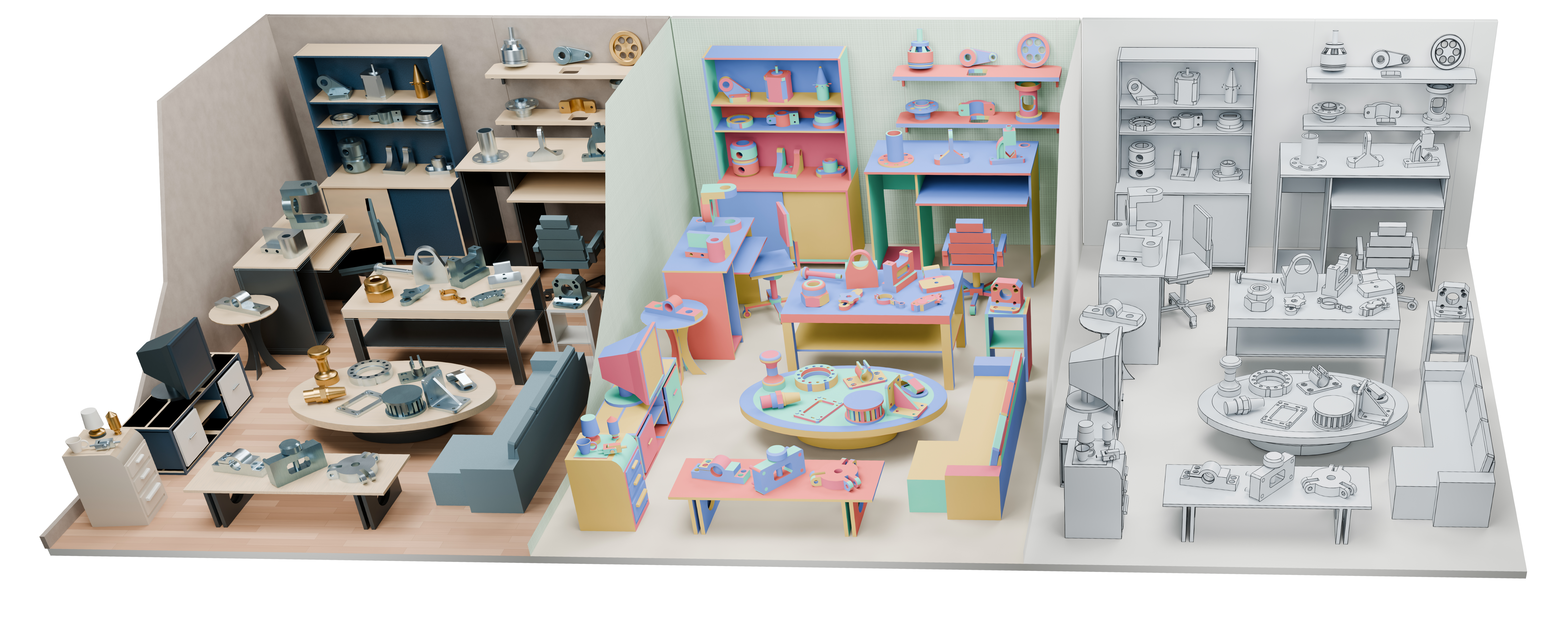}\par
      \caption{Gallery of BrepRevise results on furniture and CAD models. From left to right: input triangle meshes, surface instance partitions, and reconstructed B-rep models.}
      \label{fig:teaser}
    \end{minipage}\par
    \vspace{\textfloatsep}
  \endgroup
}
\makeatother

\begin{document}
\maketitle
\begin{abstract}
Reconstructing geometrically accurate and topologically consistent boundary representations (B-reps) from meshes remains a key challenge in CAD reverse engineering. Local geometric cues alone are often insufficient to reliably distinguish smoothly connected surface instances, leading to erroneous merging or over-segmentation. Moreover, prior segment-and-fit pipelines lack a feedback-based error correction mechanism, allowing early partitioning errors to propagate through the reconstruction pipeline and compromise reconstruction quality. To address these challenges, we propose BrepRevise, an agentic mesh-to-B-rep reconstruction framework that directly refines surface instance assignments on native meshes. A multimodal agent integrates geometric information with multiview visual observations to autonomously generate point prompts and invoke a segmentation tool for iterative refinement. To assess the global impact of local refinements, we introduce a novel 3D execution feedback mechanism that compares the complete current and candidate 3D partitions, guiding the agent's partition update and termination decisions. Furthermore, we construct a dataset of multi-round tool-interaction trajectories for supervised fine-tuning (SFT) and subsequently optimize the agent's point-prompting policy via group relative policy optimization (GRPO) with 3D execution rewards. Extensive experiments demonstrate that BrepRevise outperforms state-of-the-art methods in both surface instance segmentation accuracy and B-rep reconstruction quality.
\end{abstract}

\section{Introduction}
\label{sec:intro}

Reconstructing geometrically faithful and topologically consistent boundary representations (B-reps) from meshes remains a central challenge in CAD reverse engineering~\cite{nehme2026cadfit}. Although recent advances in 3D reconstruction and generation~\cite{li2025triposg,hunyuan3d2025hunyuan3d21,xiang2025trellis,xiang2025trellis2} have enabled the generation of high-quality meshes, these discrete representations typically do not explicitly encode the surface instances and trimming topology required for CAD.   Reliable surface instance partitioning is therefore essential for recovering the surface support regions required for B-rep reconstruction. Yet smooth transitions, locally similar geometry, and indistinct boundaries introduce ambiguity in surface instance assignments, resulting in erroneous merging and over-segmentation that degrade reconstruction quality.

Existing B-rep reconstruction approaches span surface decomposition and fitting~\cite{liu2024splitandfit}, joint geometry–topology prediction~\cite{guo2022complexgen}, and continuous-field representations~\cite{liu2026dualbrep}. However, advances in geometric representation~\cite{liu2025hola,li2024sfmcad,wang2020pienet} do not necessarily resolve ambiguity in discrete instance assignments. In segment-and-fit pipelines with fixed instance assignments, partitioning errors yield mixed or fragmented support regions and propagate into surface fitting and topology recovery, while subsequent optimization of continuous surface parameters cannot directly correct fixed discrete labels. This structural mismatch between discrete partition decisions and continuous geometric optimization underscores the need for feedback mechanisms to correct early partitioning errors.

To mitigate local geometric ambiguity, prior work has leveraged multiview observations~\cite{gao2025partgs,yang2025sgcr} as complementary evidence of global shape and spatial relationships~\cite{umam2024partdistill,zhong2024meshsegmenter}. Meanwhile, some agentic CAD reconstruction methods~\cite{lu2026cadforge,hu2026itercad,li2026seekcad} generate and execute modeling programs, using execution feedback to search over construction operations and parameters. However, their decisions primarily concern modeling commands rather than directly correcting erroneous surface instance assignments on existing meshes. Given an input mesh with known geometry and face connectivity, the key is to recover reliable surface instance partitions. This raises a central question: Can a multimodal agent operate directly on native-mesh surface partitions to autonomously identify and correct erroneous assignments?

To this end, we propose BrepRevise, an agentic B-rep reconstruction framework that directly targets surface instance correction on native meshes. We treat the current partition as a sequential decision-making state and iteratively correct instance assignments through multimodal reasoning and autonomous tool interaction. Specifically, a topology-aware graph network first predicts a coarse instance partition over native mesh triangles. A multimodal agent then combines multiview visual observations, textual 3D partition information, and interaction history to localize correction targets, generate structured point prompts, and invoke a segmentation tool to predict 2D masks. This design decouples high-level surface instance reasoning from pixel-level mask prediction to produce executable local correction proposals.

\begin{figure*}[t]
  \centering
  \includegraphics[width=\textwidth]{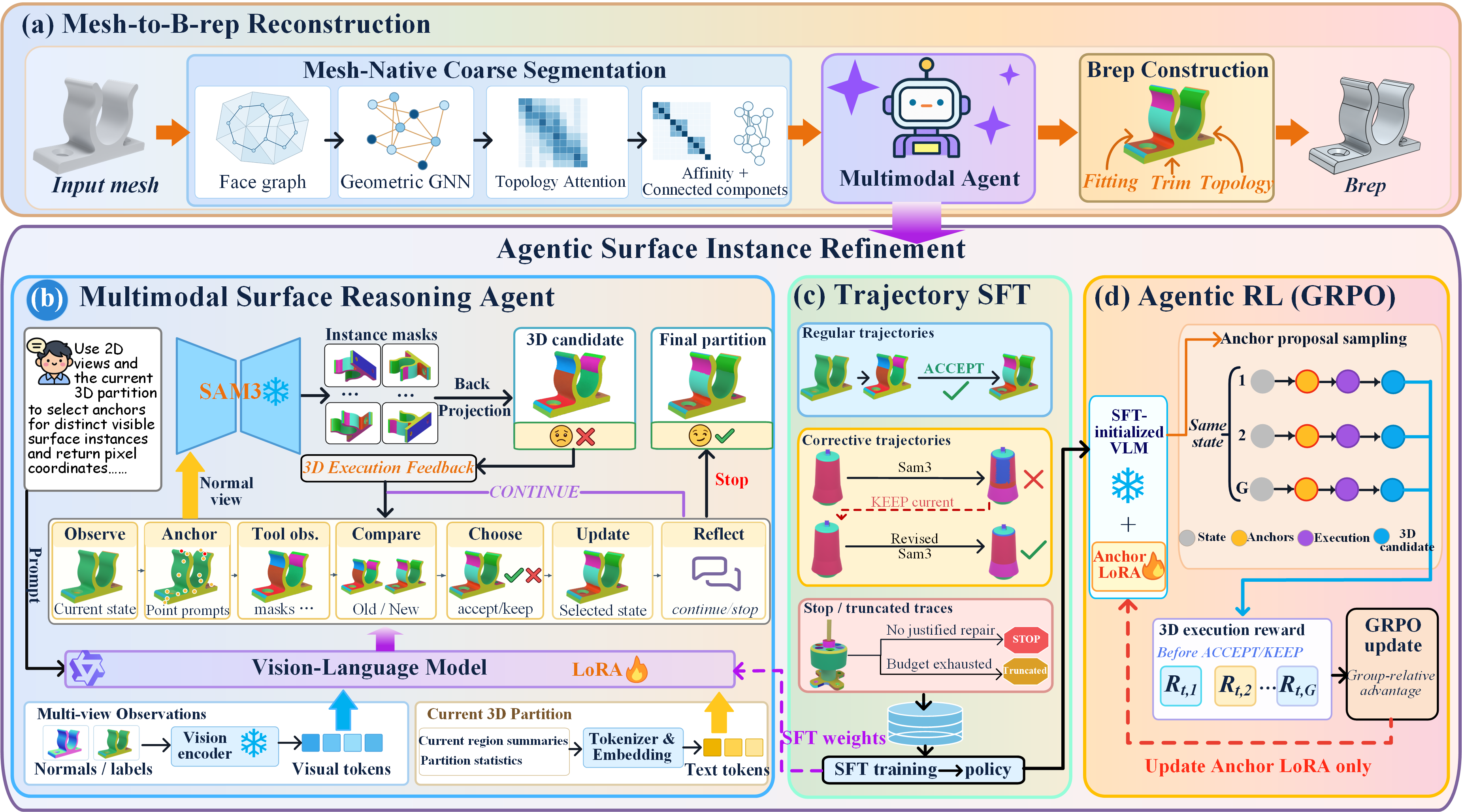}
  \caption{Overview of BrepRevise. (a) Coarse-to-fine mesh-to-B-rep reconstruction pipeline; (b) multimodal surface reasoning agent with autonomous point prompting and 3D execution feedback; (c) cold-start supervised fine-tuning on multi-turn tool-interaction trajectories; (d) point-prompting policy optimization using GRPO with 3D execution rewards.}
  \label{fig:framework}
\end{figure*}

However, local 2D segmentation results do not necessarily improve the overall 3D partition and may even disrupt correctly segmented surface instances. To address this issue, we introduce a 3D execution feedback mechanism. Mask back-projection and multiview fusion produce a complete candidate 3D partition, while region-constrained updates preserve instance assignments outside affected regions. Based on multimodal observations of the current and candidate partitions, the agent assesses the resulting instance structure, decides whether to accept the update, and uses the selected state to guide subsequent prompting and termination decisions. This enables closed-loop correction that balances recovery of erroneous instances with preservation of existing correct instances.

Furthermore, static surface instance annotations do not provide the interaction supervision required for candidate selection, adjustment after failed attempts, and termination decisions. We therefore construct a dataset comprising 8,652 multi-round tool-interaction trajectories and 23,793 question–answer pairs. We first use supervised fine-tuning (SFT) to learn the complete interaction workflow and subsequently apply group relative policy optimization (GRPO) with 3D execution rewards to optimize the point-prompting policy based on actual partition correction outcomes. Extensive experiments demonstrate that BrepRevise outperforms state-of-the-art methods in both surface instance segmentation accuracy and B-rep reconstruction quality.

Our main contributions are as follows:
\begin{itemize}
  \clubpenalty=10000
  \widowpenalty=10000
  \brokenpenalty=10000
  \item We propose BrepRevise, which formulates surface instance refinement on native meshes as a sequential decision-making process and iteratively corrects instance assignments through multimodal reasoning, autonomous point prompting, and tool interaction.
  \item We propose a 3D execution feedback mechanism that evaluates the impact of local operations on the overall instance structure using complete candidate 3D partitions. Combined with region-constrained updates, candidate selection, and adaptive termination, it enables closed-loop correction that balances the recovery of erroneous instances with the preservation of existing correct instances.
  \item We construct a multi-round tool-interaction trajectory dataset and develop a two-stage policy learning strategy. SFT learns the complete interaction decision-making workflow, while GRPO with 3D execution rewards optimizes the point-prompting policy to enhance the agent's autonomous surface instance correction capabilities.
\end{itemize}

\section{Related Work}
\label{sec:related_work}

\subsection{B-rep Reconstruction}
\label{sec:related_brep}

Existing B-rep reconstruction methods span surface decomposition and fitting~\cite{li2019spfn,yan2021hpnet,cherenkova2024spelsnet,huang2021primitivenet,yu2022gocopp}, joint geometry–topology prediction, and continuous-field representations. Within decomposition-and-fitting pipelines, ParSeNet~\cite{sharma2020parsenet} and SED-Net~\cite{li2023sednet} focus on improving surface decomposition, while Point2CAD~\cite{liu2024point2cad} and Mesh2Brep~\cite{shen2025mesh2brep} integrate surface fitting, trimming, and topology recovery to reconstruct B-reps. Along complementary directions, ComplexGen~\cite{guo2022complexgen} jointly predicts geometric entities and their associations, whereas DualBrep~\cite{liu2026dualbrep} represents shape geometry and surface partitions using continuous dual distance fields. Despite these advances, reliable surface instance support regions remain critical to downstream geometric and topological recovery in partition-dependent reconstruction pipelines.

\subsection{Vision-Guided and Agentic Reconstruction}
\label{sec:related_segmentation}

To enhance visual discrimination in 3D geometric partitioning, Segment Any Mesh~\cite{tang2024segmentanymesh} and SAMPart3D~\cite{yang2024sampart3d} leverage 2D visual priors for 3D part segmentation, while CADDreamer~\cite{li2025caddreamer} and BrepGaussian~\cite{yu2026brepgaussian} further exploit multiview cues for CAD surface partitioning. Although these approaches strengthen the connection between visual evidence and 3D surface structure, integrating visual cues with autonomous tool interaction for iterative surface instance correction remains underexplored. Furthermore, SegAgent~\cite{zhu2025segagent} explores autonomous point prompting and tool interaction for 2D interactive segmentation but does not address 3D surface instance feedback and refinement on native meshes. Meanwhile, language-model-based CAD reconstruction has advanced program synthesis~\cite{you2025img2cad} and execution-aware decision-making. cadrille~\cite{kolodiazhnyi2026cadrille} optimizes CAD program generation using execution-derived rewards, whereas CADFather~\cite{savrasov2026cadfather} leverages intermediate geometry and execution feedback to guide multi-turn CAD program search. In contrast, BrepRevise treats surface instance partitions on native meshes as decision states and uses autonomous point prompting and feedback from complete 3D candidate partitions to guide iterative instance correction.

\section{Methodology}
\label{sec:method}

\subsection{Mesh-to-B-rep Reconstruction}
\label{sec:method_overview}

As illustrated in Fig.~\ref{fig:framework}(a), given a mesh \(\mathcal M=(\mathcal V,\mathcal F)\), where \(\mathcal V\) and \(\mathcal F\) denote the vertex and triangular face sets, respectively, we aim to reconstruct a B-rep consistent with the input geometry, comprising trimmed parametric surfaces and explicit topological relationships. We define a surface instance partition as \(\mathcal P=\{\mathcal S_k\}_{k=1}^{K}\), where each support region \(\mathcal S_k\subseteq\mathcal F\) is nonempty, and the regions are pairwise disjoint and collectively cover all mesh faces. BrepRevise adopts a two-stage coarse-to-fine surface instance recovery framework, comprising coarse partition initialization and agentic instance refinement. Starting from the initial partition \(\mathcal P_0\), the framework iteratively corrects instance assignments to obtain the refined partition \(\mathcal P_T\), while preserving the geometry and face identities of the native mesh.

Specifically, in the coarse segmentation stage, we construct a face adjacency graph over native mesh triangles and employ a topology-aware graph network to jointly model geometric features and mesh connectivity. The network incorporates graph-distance and relative geometric biases into its attention mechanism to capture inter-face relationships. It predicts affinities between adjacent faces indicating their likelihood of belonging to the same surface instance, followed by connected-component decoding to obtain the coarse partition \(\mathcal P_0\). However, smoothly connected surfaces or locally similar geometry may produce erroneously high affinities across distinct instances. Due to the transitive propagation of connectivity, even a few incorrect connections can merge multiple independent surfaces into a single instance, causing widespread assignment errors. Therefore, the coarse partition serves as the initial state for subsequent agentic refinement. The coarse segmentation network is trained independently and remains frozen during agent training.

Given the refined partition \(\mathcal P_T\), we fit analytic supporting surfaces to its instance regions and resort to neural free-form surface fitting when analytic fitting fails to meet the required criteria. Subsequently, we refine local support-region assignments for consistency with the fitted geometry and perform surface intersection, trimming, and topology assembly to construct an explicit B-rep.

\subsection{3D Feedback-Guided Refinement}
\label{sec:method_agent}

As illustrated in Fig.~\ref{fig:framework}(b), BrepRevise initializes the refinement process with the coarse partition \(\mathcal P_0\) and iteratively corrects surface instance assignments on native meshes through closed-loop interaction between a multimodal agent and the SAM3~\cite{carion2026sam3} segmentation tool. The current 3D partition serves as the core decision state, while the agent autonomously generates point prompts and leverages 3D execution feedback to guide partition updates and subsequent decisions.

\begin{figure}[tbp]
  \centering
  \includegraphics[width=\linewidth]{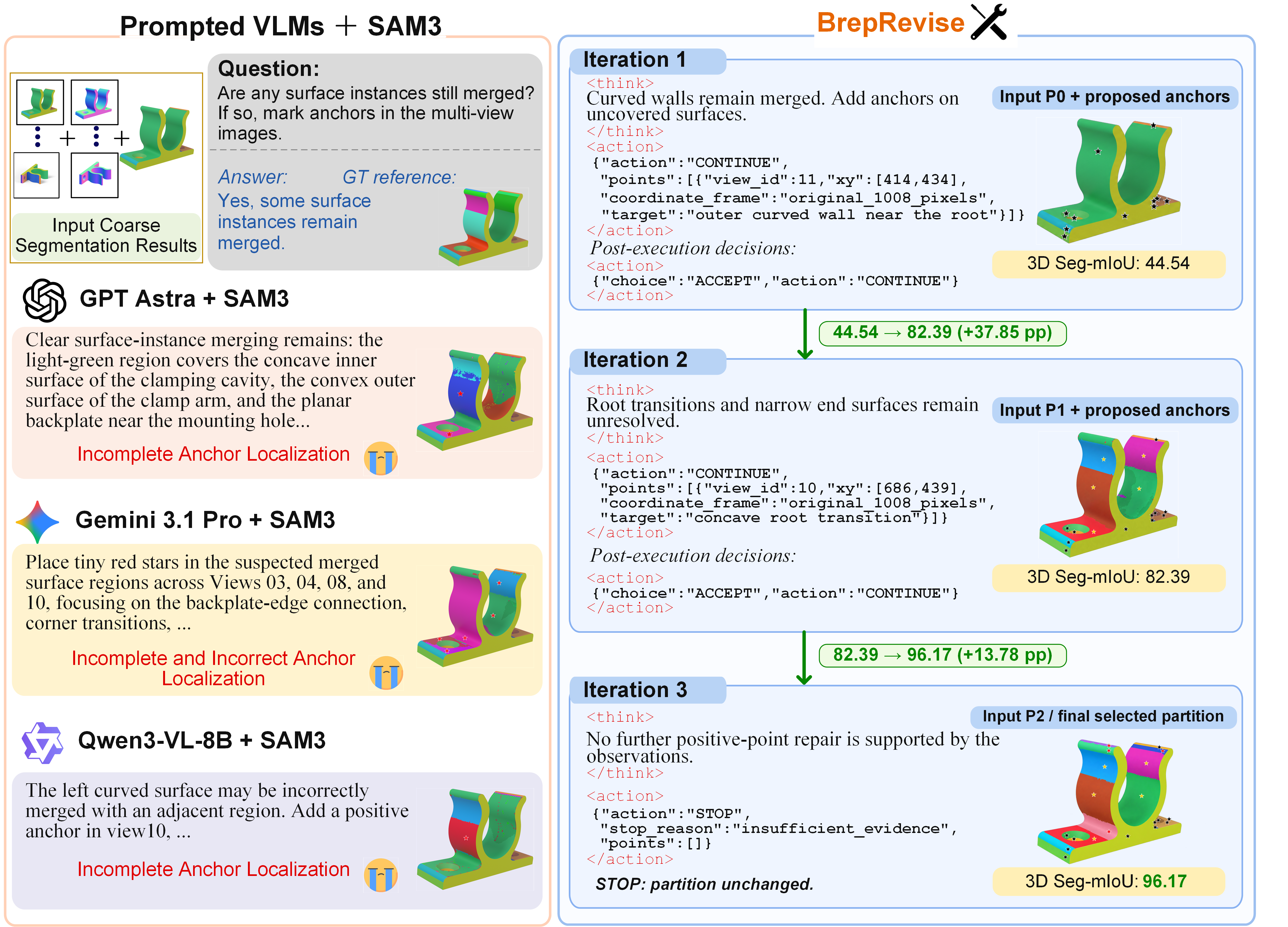}
  \caption{Autonomous point prompting and 3D feedback-guided surface instance refinement. Left: responses from a prompted VLMs and the corresponding SAM3 segmentation results. Right: BrepRevise accepts two successive partition updates guided by 3D execution feedback before autonomously terminating. Images and scores represent the current partition before each update, while arrows indicate metric changes following accepted updates. Stars denote positive point prompts, and pp denotes percentage points. GT and evaluation scores are used only for offline analysis and are not provided to the agent.}
  \label{fig:interaction}
\end{figure}

\noindent\textbf{Multimodal Point Prompting.}\enspace Let \(\mathcal P_t\) denote the current partition at the beginning of interaction round \(t\), where \(t=0\) corresponds to the initial state. Under a fixed camera configuration, we generate multiview observations \(\mathcal I_t\) comprising partition renderings and normal maps. We further organize 3D partition information derived from mesh geometry and current instance assignments into a textual description \(\mathcal D_t\), forming the multimodal observation \(\mathcal O_t=(\mathcal I_t,\mathcal D_t)\). Conditioned on the current observation and interaction history \(\mathcal H_t\), the agent generates reasoning text \(r_t\) and a structured action \(a_t\):
\begin{equation}
  (r_t,a_t)\sim\pi_\theta(\cdot\mid\mathcal O_t,\mathcal H_t).
  \label{eq:agent_policy}
\end{equation}

Here, \(\mathcal H_t\) records previously executed point prompts, execution feedback, and partition selection outcomes. When proposing a correction, the agent generates a set of new point prompts \(\mathcal A_t=\{(v_j,\mathbf p_j)\}_{j=1}^{m_t}\), where \(m_t\) is the number of correction anchors, \(v_j\) denotes the view index, and \(\mathbf p_j=(x_j,y_j)\) represents pixel coordinates in the corresponding original view. The agent identifies correction targets based on suspected partitioning errors and preferentially places correction anchors within the visible interiors of the target surfaces. In contrast, base anchors are generated deterministically from the current partition by selecting, for each visible instance in each view, the interior pixel farthest from its projected boundary. After validating the prompts, the executor queries SAM3 on the corresponding normal maps, treating each base or correction anchor as an independent positive point prompt. The resulting masks undergo within-view response competition to form pixel-level partitions. Base anchors are recomputed from the selected partition at each round, while previous correction anchors are retained in the interaction history. If the agent decides to terminate directly, the current partition is preserved and tool execution is skipped.

\noindent\textbf{3D Execution Feedback.}\enspace Local 2D segmentation results do not necessarily improve the overall 3D partition and may even disrupt previously correct instances. To address this issue, we introduce a 3D execution feedback mechanism comprising three sequential stages: 3D instance fusion, region-constrained candidate construction, and feedback observation generation. Together, these stages enable the agent to assess the global impact of local refinements.

Specifically, we first back-project the predicted 2D masks onto native mesh faces using pixel-to-triangle correspondences retained during rasterization. Cross-view instance associations are established through mutual-best matching based on area-weighted IoU over jointly visible face support regions, with each association group containing at most one mask from each view. Subsequently, cross-view voting produces face-level instance labels, while faces lacking valid observational support retain their current assignments to ensure complete mesh coverage.

Since mask competition and cross-view fusion may affect unrelated instances, we further introduce region-constrained updates. Let \(\mathcal E_t\subseteq\mathcal F\) denote the union of current instance regions intersected by the newly proposed correction anchors. Label modifications are restricted to \(\mathcal E_t\), yielding the candidate face labels:
\begin{equation}
  \widetilde{\ell}_t(f)=
  \begin{cases}
    \ell_t^{\mathrm{fuse}}(f), & f\in\mathcal E_t,\\
    \ell_t(f), & f\notin\mathcal E_t.
  \end{cases}
  \label{eq:restricted_update}
\end{equation}

Here, \(\ell_t(f)\) denotes the current instance label, while \(\ell_t^{\mathrm{fuse}}(f)\) denotes the fused and completed label reindexed within the update region. The reindexed label set is disjoint from the labels outside \(\mathcal E_t\). This produces a complete candidate 3D partition \(\widetilde{\mathcal P}_t\) over all native mesh faces while preserving instance assignments outside the update region. Within \(\mathcal E_t\), labels can be reassigned across existing instances, allowing erroneously merged regions to be separated or fragmented instances with identical fused labels to be merged. Such merging requires all involved instance regions to be included in the update region.

We then render the candidate partition under the same camera configuration and generate execution feedback comprising multiview renderings and textual 3D descriptions. By comparing the current and candidate partitions, the agent assesses changes in target instance assignments, the integrity of existing surface support regions, and newly introduced fragments. It subsequently outputs \mbox{ACCEPT} or \mbox{KEEP} to adopt the candidate partition or retain the current state, respectively. The state transition is defined as
\begin{equation}
  \mathcal P_{t+1}=
  \begin{cases}
    \widetilde{\mathcal P}_t, & c_t=\mathrm{ACCEPT},\\
    \mathcal P_t, & c_t=\mathrm{KEEP}.
  \end{cases}
  \label{eq:partition_transition}
\end{equation}

Here, \(c_t\) denotes the partition selection decision. Based on the selected state \(\mathcal P_{t+1}\) and interaction history, the agent independently determines whether further refinement is warranted, outputting \mbox{CONTINUE} or \mbox{STOP}. Thus, it may terminate after accepting a candidate or continue refining after rejecting one. The current action, execution feedback, and selection outcome are recorded in the interaction history, while the next-round observation is generated from the actual selected partition.

As illustrated in the right panel of Fig.~\ref{fig:interaction}, the agent first separates erroneously merged surfaces and subsequently uses the updated 3D partition to localize residual transition regions, progressively improving segmentation quality before autonomously terminating. Ground-truth instance annotations and evaluation scores are not available to the agent during inference. Interaction terminates either autonomously or upon reaching the predefined round limit, and the final partition \(\mathcal P_T\) is passed to the B-rep reconstruction backend.

\subsection{Trajectory-Based Policy Learning}
\label{sec:method_learning}
\noindent\textbf{Trajectory Construction and SFT.}\enspace The ABC dataset~\cite{koch2019abc} provides static surface instance annotations but lacks sequential decision supervision for candidate selection, corrective actions, and autonomous termination. To address this limitation, we employ GPT Astra to guide multi-round tool interactions, supplemented by human verification, constructing a dataset of 8,652 interaction trajectories and 23,793 question--answer pairs. As shown in Fig.~\ref{fig:framework}(c), the dataset covers three representative trajectory types: regular trajectories capture successful corrections and candidate acceptance; corrective trajectories record point-prompt adjustments following candidate rejection; and termination and truncated trajectories distinguish autonomous termination from interaction budget exhaustion. Failed actions and their execution feedback are retained as historical context for subsequent decisions, while budget exhaustion is treated as an external termination condition rather than positive supervision for autonomous termination. Based on these trajectories, we perform cold-start SFT to learn the complete interaction workflow, including point-prompt generation, candidate selection, and termination decisions, providing initialization for subsequent policy optimization.

\noindent\textbf{3D Reward-Guided GRPO.}\enspace Although trajectory supervision enables the agent to imitate demonstrated interactions, it does not directly optimize the actual 3D refinement outcomes of different point prompts. In particular, the effectiveness of a point prompt depends on the resulting 3D instance partition after tool execution and cross-view fusion, rather than solely on the plausibility of its spatial localization. We therefore introduce execution-based policy optimization to directly evaluate the refinement utility of candidate point prompts.

Specifically, as illustrated in Fig.~\ref{fig:framework}(d), given the current observation and interaction history \(h_t=(\mathcal O_t,\mathcal H_t)\), we sample \(G\) candidate point-prompt proposals from the sampling policy. Each proposal is independently executed from the same current partition \(\mathcal P_t\) through a fixed segmentation and fusion pipeline, producing a candidate partition \(\widetilde{\mathcal P}_{t,i}\). Before candidate selection, we compute the reward based on the complete 3D execution result:
\begin{equation}
  \begin{aligned}
    R_i ={}& Q(\widetilde{\mathcal P}_{t,i},\mathcal P^\star)
             - Q(\mathcal P_t,\mathcal P^\star)\\
           &-\lambda_{\mathrm{pres}}D_i
             -\lambda_{\mathrm{cost}}C_i.
  \end{aligned}
  \label{eq:execution_reward}
\end{equation}

Here, \(\mathcal P^\star\) denotes the training annotations, while \(Q\) measures the overall partition quality through matching between predicted instances and ground-truth surfaces. \(D_i\) and \(C_i\) quantify the degradation of existing instance quality and tool invocation costs, respectively, with nonnegative weights. Accordingly, the reward jointly accounts for instance recovery gains, preservation of existing instances, and interaction costs, providing an optimization signal grounded in actual 3D execution outcomes. Based on the within-group rewards, we compute relative advantages and apply GRPO to optimize only the point-prompting LoRA parameters, while candidate selection and termination decisions remain governed by the frozen SFT policy. Detailed reward definitions and training configurations are provided in the supplementary material.

\begingroup
\raggedbottom
\clubpenalty=10000
\widowpenalty=10000
\section{Experiments}
\label{sec:experiments}

\subsection{Experimental Setup}
\label{sec:experimental_setup}

\noindent\textbf{Datasets.}\enspace We select CAD models with 10–100 B-rep faces from the ABC dataset~\cite{koch2019abc}, retaining 22,130 models after removing multi-body and duplicate samples. To increase shape diversity, we additionally include 654 indoor object meshes from ModelNet10~\cite{wu2015modelnet}. The resulting dataset comprises 22,784 models, with 17,966 for training, 2,409 for validation, and 2,409 for testing. Additionally, we analyze 1,500 generated meshes from Sol + Blender, Hunyuan3D-2.1, and TripoSG to explore the applicability of BrepRevise to generated geometry.

\noindent\textbf{Evaluation Metrics.}\enspace We evaluate geometric accuracy, surface instance segmentation, and topological recovery. Geometric accuracy is measured using symmetric Chamfer distances, CD\(_S\) and CD\(_E\)~\cite{liu2026dualbrep}, for surface and boundary errors, respectively, under a common normalized coordinate system. Surface instance segmentation is evaluated using mIoU~\cite{sharma2020parsenet} and instance-level F1-score~\cite{kirillov2019panoptic} based on one-to-one instance matching, with an IoU threshold of 0.5 for F1. Topological recovery is assessed using Topology-F1\(_{FE}\)~\cite{liu2024splitandfit}, which measures face--edge incidence accuracy after geometric matching. Detailed sampling, matching, and evaluation protocols are provided in the supplementary material.

\noindent\textbf{Implementation Details.}\enspace BrepRevise employs Qwen3-VL-8B-Instruct~\cite{bai2025qwen3vl} as the policy model and SAM3 fine-tuned on ABC as the segmentation tool. The coarse segmentation network and SAM3 remain frozen during agent training. We train the agent on eight NVIDIA A100 GPUs using a two-stage LoRA-based strategy~\cite{hu2022lora}. SFT learns the complete interaction workflow, while GRPO optimizes the point-prompting policy through a separate anchor LoRA adapter. Candidate selection and termination decisions use the frozen SFT policy. During GRPO, four candidate proposals are sampled per state. At inference, the agent performs at most three refinement rounds with autonomous early termination. Additional training hyperparameters and implementation details are provided in the supplementary material.

\subsection{Comparison with Prior Methods }
\label{sec:comparisons}

\begin{figure*}[t]
  \centering
  \includegraphics[width=\textwidth]{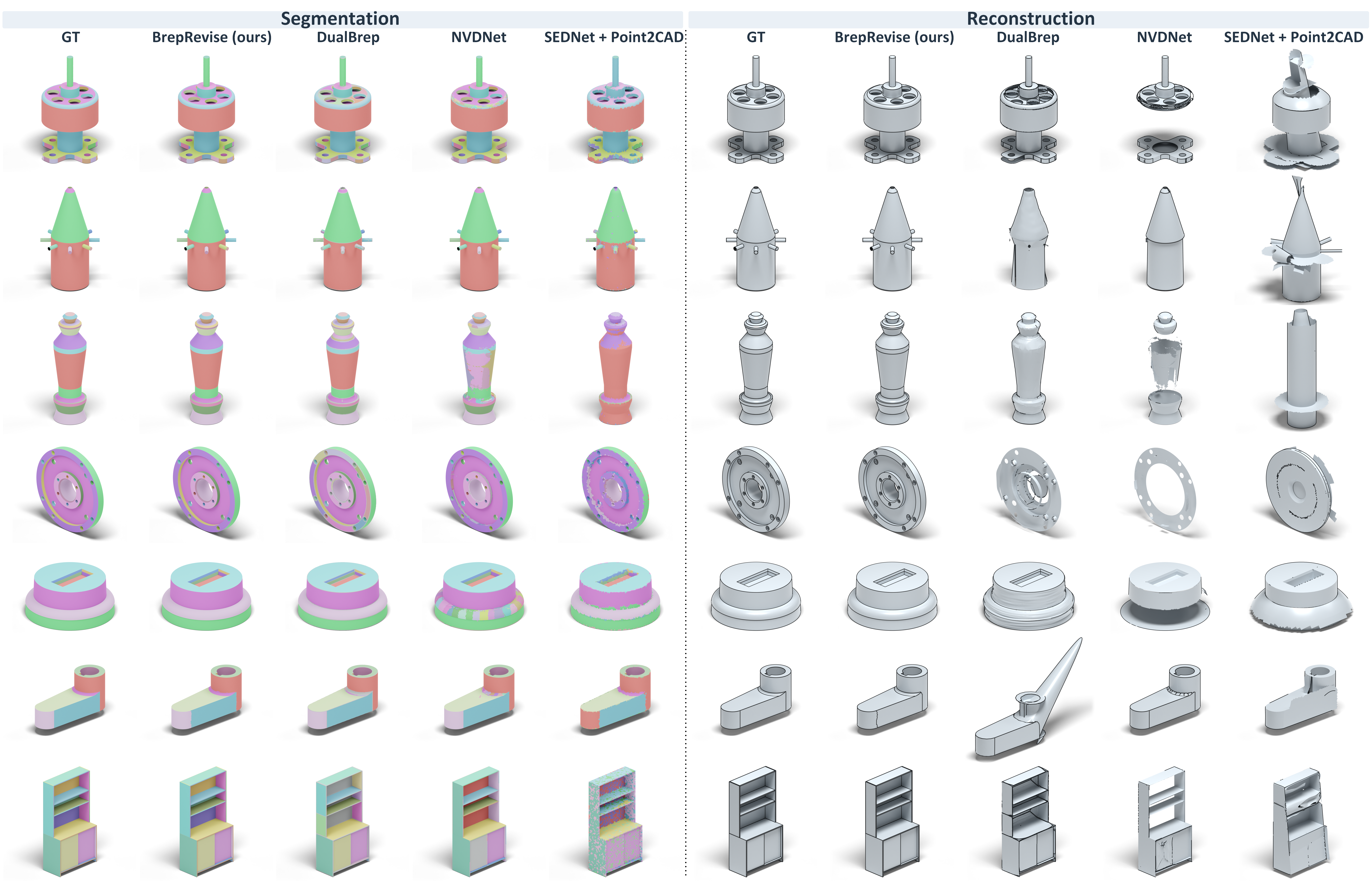}
  \caption{Qualitative comparison of surface instance segmentation and B-rep reconstruction across methods.}
  \label{fig:comparison}
\end{figure*}

\noindent\textbf{Baseline Methods.}\enspace We compare BrepRevise against three representative B-rep reconstruction baselines: SED-Net + Point2CAD, NVDNet, and DualBrep. NVDNet employs the same reconstruction backend as BrepRevise to isolate the impact of surface instance partitioning on downstream reconstruction. Implementation details and input adaptations are provided in the supplementary material.

\begin{table}[tbp]
  \centering
  \captionsetup{position=top,skip=3pt}
  \caption{Quantitative comparison of surface instance segmentation and B-rep reconstruction. The best and second-best results are highlighted in \textbf{bold} and \underline{underlined}, respectively. SED+P2CAD denotes SED-Net + Point2CAD, evaluated using its original point-cloud pipeline. \({}^{\ddagger}\) indicates the use of the same reconstruction backend as BrepRevise.}
  \label{tab:comparison}
  \small
  \setlength{\tabcolsep}{2pt}
  \renewcommand{\arraystretch}{1.0}
  \setlength{\aboverulesep}{0.35ex}
  \setlength{\belowrulesep}{0.4ex}
  \begin{tabular*}{\linewidth}{@{\extracolsep{\fill}}lrrrrr@{}}
    \toprule
    \multicolumn{1}{c}{\multirow{2}{*}[-0.25ex]{Method}} & \multicolumn{2}{c}{Segmentation} & \multicolumn{3}{c}{B-rep Recon.} \\
    \cmidrule(lr){2-3}\cmidrule(l){4-6}
    & mIoU\,$\uparrow$ & F1\,$\uparrow$ & CD$_S$\,$\downarrow$ & CD$_E$\,$\downarrow$ & F1$_{FE}$\,$\uparrow$ \\
    \midrule
    SED+P2CAD & 56.90 & 60.08 & 0.02695 & 0.03471 & 52.83 \\
    NVDNet$^{\ddagger}$ & 74.81 & 67.13 & \underline{0.01686} & \underline{0.00745} & \underline{71.21} \\
    DualBrep & \underline{76.86} & \underline{72.10} & 0.02048 & 0.02118 & 66.85 \\
    \midrule
    BrepRevise & \textbf{81.57} & \textbf{78.49} & \textbf{0.01239} & \textbf{0.00596} & \textbf{77.43} \\
    \bottomrule
  \end{tabular*}
\end{table}

\noindent\textbf{Quantitative Comparison.}\enspace As shown in Table~\ref{tab:comparison}, BrepRevise achieves the best performance across all five metrics covering surface instance segmentation, geometric reconstruction, and face--edge incidence recovery. Specifically, it achieves an mIoU of 81.57\% and an instance F1 of 78.49\%, outperforming DualBrep by 4.71 and 6.39 percentage points, respectively. Under a shared reconstruction backend, BrepRevise reduces CD\(_S\) and CD\(_E\) by 26.51\% and 20.00\%, respectively, compared with NVDNet, while improving Topology-F1\(_{FE}\) by 6.22 percentage points to 77.43\%. These results indicate that more accurate surface instance support regions contribute to improved downstream geometric reconstruction and face--edge incidence recovery.

\noindent\textbf{Qualitative Comparison.}\enspace Figure~\ref{fig:comparison} presents surface instance partitions and their corresponding B-rep reconstructions. SED-Net + Point2CAD exhibits fragmented instances and noisy boundaries, accompanied by anomalous surface extensions and local contour defects in reconstruction. NVDNet produces irregular and strip-like over-segmentation on surfaces of revolution and annular transition regions, resulting in missing local geometry and distorted contours. Although DualBrep recovers relatively complete surface instances in some cases, its reconstructions still exhibit abnormal surface extensions, geometric distortions, and missing structures. In contrast, BrepRevise recovers more complete and coherent surface instance support regions, better preserving thin structures, holes, and local transition surfaces in the reconstructed B-reps, consistent with the quantitative results in Table~\ref{tab:comparison}.

\subsection{Ablation Studies}
\label{sec:ablations}

\begin{table}[!t]
  \centering
  \caption{Ablation of agentic refinement and two-stage policy learning. \(\checkmark\) indicates enabled components. Best and second-best results are shown in \textbf{bold} and \underline{underlined}, respectively.}
  \label{tab:ablation}
  \footnotesize
  \setlength{\tabcolsep}{1pt}
  \renewcommand{\arraystretch}{1.05}
  \begin{tabular*}{\linewidth}{@{\extracolsep{\fill}}lcccccccc@{}}
    \toprule
    \multirow{2}{*}[-0.25ex]{Variant} & \multicolumn{1}{c}{\multirow{2}{*}[-0.25ex]{Agent}} & \multicolumn{1}{c}{\multirow{2}{*}[-0.25ex]{SFT}} & \multicolumn{1}{c}{\multirow{2}{*}[-0.25ex]{GRPO}} & \multicolumn{2}{c}{Segmentation} & \multicolumn{3}{c}{B-rep Recon.} \\
    \cmidrule(lr){5-6}\cmidrule(l){7-9}
    & & & & mIoU\,$\uparrow$ & F1\,$\uparrow$ & CD$_S$\,$\downarrow$ & CD$_E$\,$\downarrow$ & F1$_{FE}$\,$\uparrow$ \\
    \midrule
    A: Coarse &  &  &  & 65.86 & 63.11 & 0.03295 & 0.01531 & 58.27 \\
    B: + Agent & \(\checkmark\) &  &  & 68.12 & 66.79 & 0.02932 & 0.01361 & 61.43 \\
    C: + SFT & \(\checkmark\) & \(\checkmark\) &  & \underline{79.43} & \underline{75.05} & \underline{0.01597} & \underline{0.00823} & \underline{75.22} \\
    \midrule
    D: + GRPO & \(\checkmark\) & \(\checkmark\) & \(\checkmark\) & \textbf{81.57} & \textbf{78.49} & \textbf{0.01239} & \textbf{0.00596} & \textbf{77.43} \\
    \bottomrule
  \end{tabular*}
\end{table}

\noindent\textbf{Framework and Policy Learning.}\enspace To evaluate the contributions of agentic refinement and two-stage policy learning, we consider four progressive configurations in Table~\ref{tab:ablation}. A uses the initial coarse partition, while B introduces a base agent with few-shot prompting. C further incorporates SFT, and D subsequently applies GRPO to optimize the point-prompting policy. B--D share the same segmentation and fusion pipeline and maximum interaction budget. Detailed experimental configurations are provided in the supplementary material.

Notably, SAM3 fine-tuned on ABC provides only prompt-conditioned segmentation and cannot autonomously identify and correct erroneous surface instances. To disentangle the contributions of the segmentation tool and agentic refinement, we additionally evaluate a non-agentic coarse-partition-plus-SAM3 baseline, with experimental results and settings provided in the supplementary material.

As shown in Table~\ref{tab:ablation}, the base agent, SFT, and GRPO progressively improve mIoU and instance F1 by 2.26/3.68, 11.31/8.26, and 2.14/3.44 percentage points, respectively. Compared with the initial coarse partition, the full model reduces CD\(_S\) and CD\(_E\) by 62.40\% and 61.07\%, respectively, and improves Topology-F1\(_{FE}\) by 19.16 percentage points, achieving the best results across all five metrics. These results demonstrate that trajectory supervision and 3D execution reward-guided optimization effectively improve surface instance partitioning and downstream B-rep reconstruction quality.

\begin{figure}[tbp]
  \centering
  \includegraphics[trim=0 7.2bp 0 0,clip,width=\linewidth]{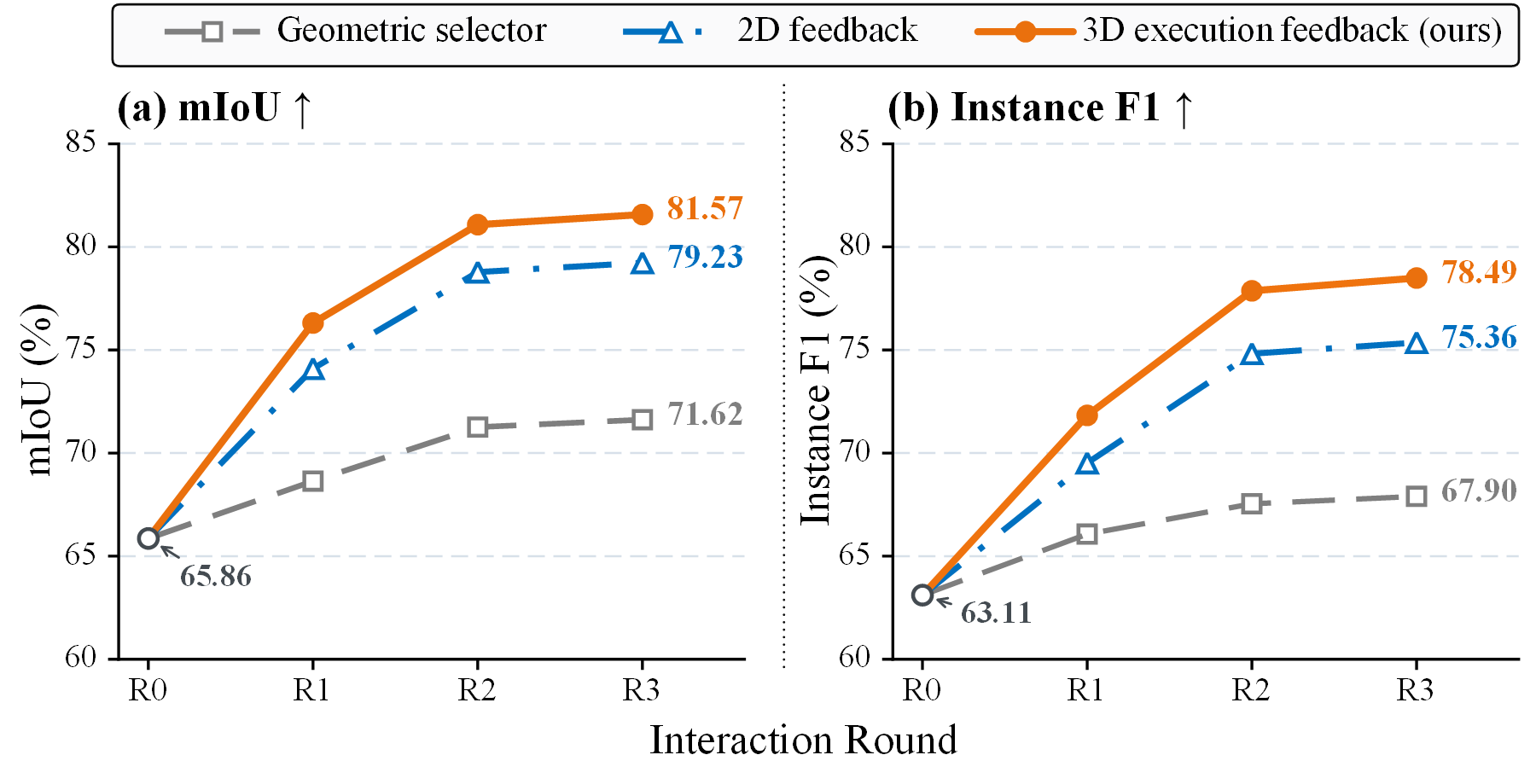}
  \caption{Multi-round ablation of candidate selection and feedback strategies. }
  \label{fig:interaction_rounds}
\end{figure}

\noindent\textbf{3D Execution Feedback.}\enspace To evaluate the effectiveness of 3D execution feedback, we compare three candidate selection strategies: geometric rule-based selection, agent decisions guided by 2D feedback, and agent decisions guided by 3D execution feedback. All three variants use the same agent model and point-prompting policy, with identical segmentation tools, cross-view fusion, region-constrained updates, and interaction budgets. They differ only in the candidate selection mechanism. Detailed selection rules and evaluation protocols are provided in the supplementary material.

As shown in Fig.~\ref{fig:interaction_rounds}, all strategies start from the same coarse partition and perform up to three refinement rounds. The 3D feedback strategy consistently achieves the best performance across refinement rounds, reaching 81.57\% mIoU and 78.49\% instance F1. Compared with 2D feedback and geometric rule-based selection, BrepRevise improves mIoU and instance F1 by 2.34/3.13 and 9.95/10.59 percentage points, respectively.

Further analysis reveals consistent performance improvements across all three strategies, with diminishing gains over successive rounds. In particular, the 3D feedback strategy achieves 81.08\% mIoU and 77.87\% instance F1 after two rounds, while the third round yields only additional gains of 0.49 and 0.62 percentage points. This suggests that most refinement gains are obtained within the first two rounds, with the third round providing modest improvements on residual instance errors. These observations provide empirical support for the three-round interaction budget.

\subsection{Generated Mesh Analysis}
\label{sec:generated_meshes}

\begin{figure}[tbp]
  \centering
  \includegraphics[width=\linewidth]{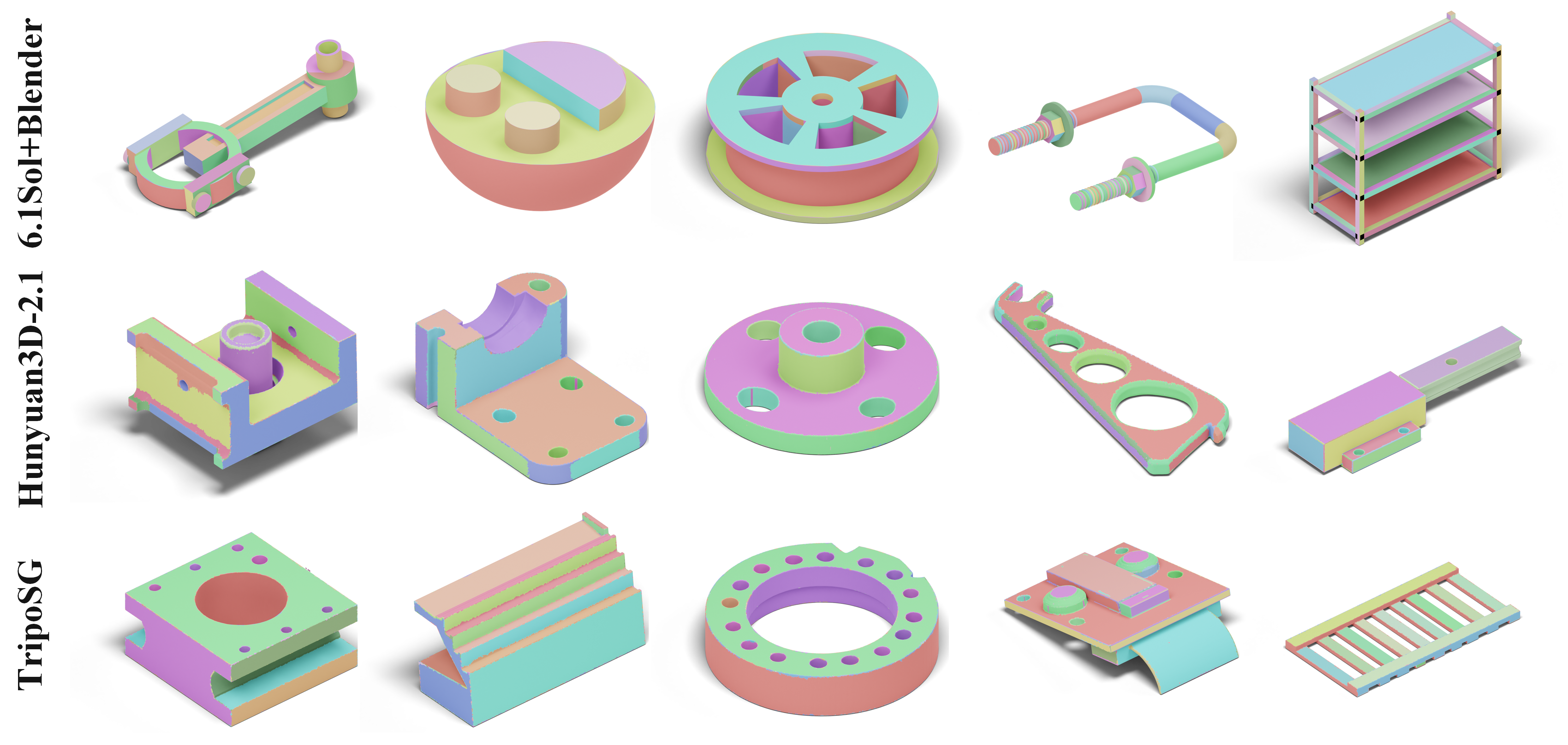}
  \caption{Surface instance segmentation results of BrepRevise on meshes from different generative sources. }
  \label{fig:generated_meshes}
  \vspace{-6pt}
\end{figure}

To explore the applicability of BrepRevise to generated meshes, we analyze models produced by 6.1 Sol + Blender, Hunyuan3D-2.1, and TripoSG. Such meshes may exhibit irregular triangulation and ambiguous surface boundaries, challenging instance discrimination based on local geometry alone. As shown in Fig.~\ref{fig:generated_meshes}, BrepRevise integrates multiview visual cues and 3D execution feedback to recover coherent surface instance partitions across different generated meshes, including major planar surfaces, curved regions, and hole walls. Nevertheless, geometric defects may still cause residual partitioning errors, and downstream B-rep reconstruction performance on generated meshes requires further quantitative validation.

\subsection{Limitations and Failure Cases}
\label{sec:limitations}

\begin{figure}[tbp]
  \centering
  \includegraphics[trim=0 18bp 0 0,clip,width=\linewidth]{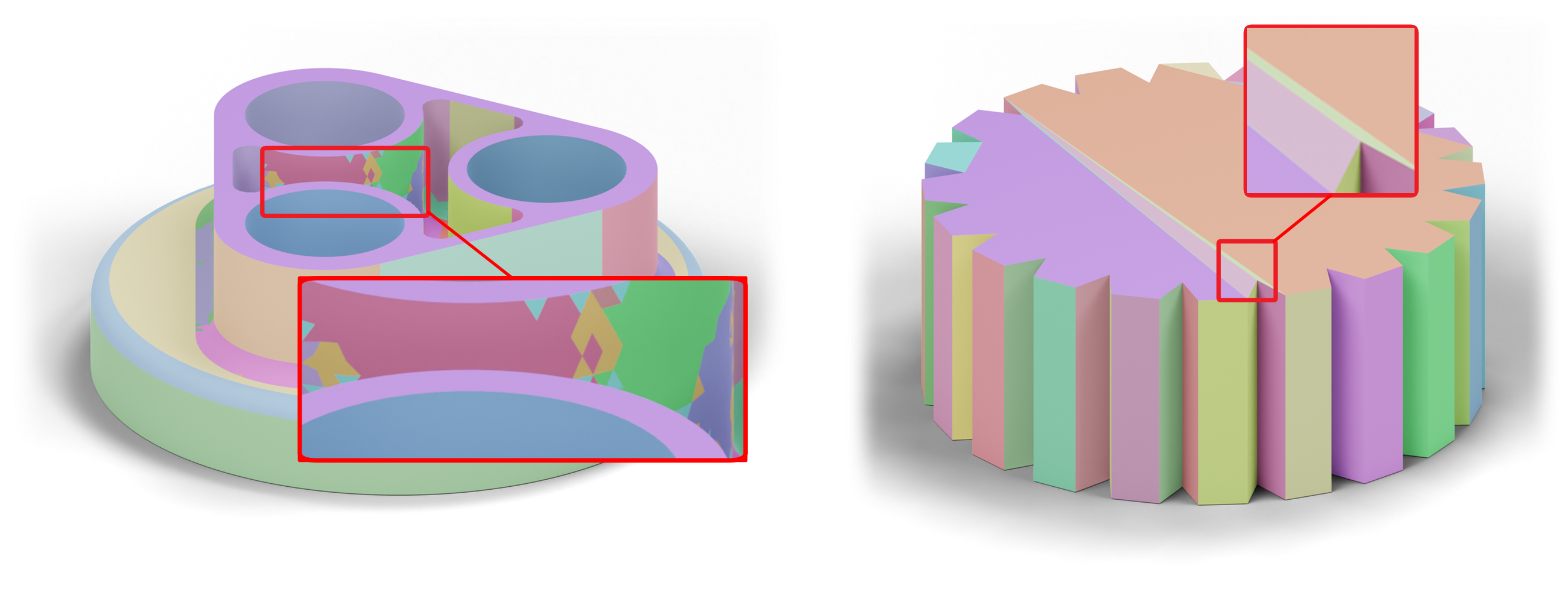}
  \caption{Failure cases of surface instance partitioning with BrepRevise.}
  \label{fig:failure_cases}
  \vspace{-6pt}
\end{figure}

BrepRevise remains limited by view coverage and input mesh quality. As illustrated in Fig.~\ref{fig:failure_cases}, occluded concave surfaces may retain fragmented partitions, while irregular triangulation in generated meshes can produce residual elongated regions even after refinement. Invisible surfaces are difficult to localize through 2D point prompts, and instance reassignment cannot repair geometric defects. Future work will explore adaptive view selection and adaptation to generated meshes to improve robustness under these conditions.

\par
\endgroup

\section{Conclusion}
\label{sec:conclusion}

In this paper, we present BrepRevise, which introduces multimodal sequential decision-making into mesh-to-B-rep reconstruction to address ambiguities in surface instance assignments and the propagation of early partitioning errors. Unlike conventional one-pass segment-and-fit pipelines, BrepRevise leverages 3D execution feedback to iteratively refine surface instance assignments on native meshes, providing more reliable support regions for subsequent geometric fitting and topology recovery. Comparative and ablation experiments demonstrate that BrepRevise improves surface instance segmentation accuracy while enhancing geometric fidelity and face--edge incidence recovery under a shared reconstruction backend, validating the effectiveness of feedback-guided instance refinement. Future work will explore improved observation of occluded surfaces and adaptation to generated meshes, extending the framework toward more complex CAD reverse engineering and single-image-to-B-rep reconstruction.

\section*{LLM Usage Statement}

Large language models assisted with language editing and stylistic refinement of this manuscript. For research purposes, Qwen3-VL-8B-Instruct served as the agent policy (Section~\ref{sec:experimental_setup}), GPT Astra served as the teacher model for constructing SFT interaction trajectories (Section~\ref{sec:method_learning}), and GPT 6.1 Sol generated Blender modeling scripts to produce meshes for the analysis in Section~\ref{sec:generated_meshes}. The authors take full responsibility for the manuscript, methodology, and reported results.

{
  \small
  \bibliography{main}
}

\end{document}


\clearpage
\setcounter{page}{1}
\maketitlesupplementary

\appendix
\counterwithin{table}{section}
\renewcommand{\thetable}{\thesection\arabic{table}}
\renewcommand{\thefigure}{S\arabic{figure}}
\section{Dataset Construction and Statistics}
\label{sec:supp-dataset}

\subsection{Dataset Construction and Splits}
\label{sec:supp-data-splits}
\label{sec:supp-data-sources}
We construct our dataset from ABC and \mbox{ModelNet10}. From ABC, we select CAD models with 10--100 B-rep faces and remove multi-body models and duplicates. For \mbox{ModelNet10}, we obtain surface region labels by mapping existing patch annotations onto the native mesh triangles. We split both datasets at the object level, using training, validation, and test ratios of \mbox{8:1:1} for ABC and approximately \mbox{4:3:3} for \mbox{ModelNet10}. All multi-view observations and interaction samples derived from the same object belong to the same split.

\label{sec:supp-data-generated}
We also construct a supplementary collection of 1,500 generated meshes. GPT~6.1~Sol + Blender, \mbox{Hunyuan3D-2.1}, and TripoSG each generate 500 meshes, with each mesh conditioned on a single rendered view of its source model. BrepRevise takes only the resulting mesh as input. We reserve this collection for qualitative analysis and exclude it from training and quantitative evaluation.

\subsection{SFT Trajectory Statistics and \mbox{GRPO Sampling}}
\label{sec:supp-data-trajectories}

\begin{figure*}[!b]
  \centering
  \includegraphics[width=\linewidth]{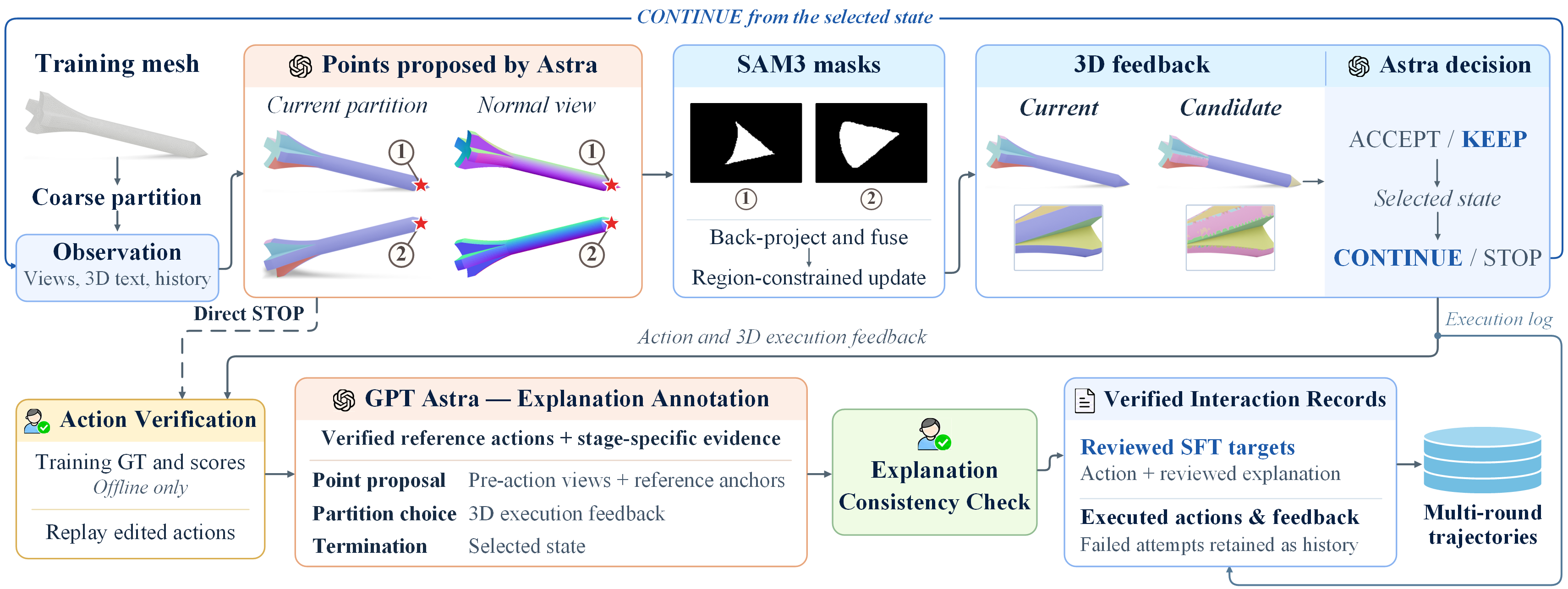}
  \caption{Teacher-guided construction of multi-round tool-interaction trajectories. GPT Astra proposes actions based on multimodal observations and uses 3D feedback from tool execution to guide subsequent decisions. Human reviewers use the training annotations to establish reference actions. In a separate call, the teacher generates explanations of these verified actions for SFT. Privileged information is excluded from the student's inputs.}
  \label{fig:supp-teacher-trajectories}
\end{figure*}

Using meshes from the ABC training split, we construct 8,652 multi-round tool-interaction trajectories comprising 23,793 question--answer pairs, with an average of 2.75 pairs per trajectory. Each trajectory follows one mesh from its initial coarse partition to the end of the interaction (Fig.~\ref{fig:supp-teacher-trajectories}). Each question--answer pair corresponds to one complete supervised response conditioned on the current observation and interaction history. For GRPO, we extract states at which the policy can propose corrective points. At each such state, we sample four point-prompt proposals online to form a single GRPO group.

\section{Implementation Details of BrepRevise}
\label{sec:supp-implementation}

\subsection{Coarse Surface Partitioning}
\label{sec:supp-coarse-partitioning}
We construct a graph whose nodes are native mesh triangles and whose edges connect triangles that share a mesh edge. A local graph network encodes per-face geometric features, and topology-aware attention aggregates these features over three-hop neighborhoods using graph distances and relative geometry. The network predicts the probability \(p_{ij}\) that adjacent triangles \(i\) and \(j\) belong to the same surface instance. At inference, we retain edges with \(p_{ij}>0.5\). The connected components of the resulting graph define a coarse partition \(\mathcal P_0\) covering all triangles. We train the network independently for 1,000 epochs using surface instance annotations from the ABC training set. Over edges with valid labels, we average the binary cross-entropy separately for the positive and negative classes. We select the checkpoint based on the number of surface instances recovered on the validation set and freeze the network during subsequent agent training and inference.

\subsection{Multimodal Point Prompting}
\label{sec:supp-point-prompting}
At each round, the observation includes a 3D geometric description of the current partition \(\mathcal P_t\), together with \mbox{\(1008\times1008\)} partition renderings and normal maps from 12 fixed orthographic views. For each visible instance in each view, we select the interior pixel farthest from its projected boundary as the base anchor. Given the multimodal observation and interaction history, the agent chooses STOP or \mbox{CONTINUE}. If it chooses \mbox{CONTINUE}, the point-prompting policy proposes corrective points \((v,x,y)\), where \(v\) is the view index and \((x,y)\) are the coordinates of a foreground pixel. Each base anchor and corrective point serves as the sole positive prompt in a separate SAM3 query on the corresponding unmarked normal map. Within each view, we assign each pixel to the query with the highest positive mask logit. Pixels with no positive response remain unassigned. We use the resulting per-view partitions and pixel-to-triangle mappings to construct the 3D candidate partition in Sec.~\ref{sec:supp-execution-feedback}.

\subsection{3D Execution Feedback and Inference}
\label{sec:supp-execution-feedback}
We back-project the masks onto the mesh using the pixel-to-triangle mappings from Sec.~\ref{sec:supp-point-prompting}. A triangle belongs to a mask's 3D support if the mask covers at least 50\% of its visible projected pixels in that view. To associate masks across views, we compute area-weighted IoU over triangles visible in both views. We merge mutually best-matching mask pairs with IoU of at least \(0.3\) in descending score order, allowing at most one mask per view in each group. Cross-view pixel voting determines the triangle labels. Triangles without a valid vote retain their instance assignments in the current partition \(\mathcal P_t\). For the update in Eq.~(2) of the main paper, the update region \(\mathcal E_t\) is the union of the current surface instances targeted by the new corrective points. We reindex the labels obtained by fusion and completion within \(\mathcal E_t\) and combine them with the original labels outside the region to form the full candidate partition~\(\widetilde{\mathcal P}_t\).

At inference, the GRPO-optimized policy proposes corrective points. The frozen SFT policy uses renderings of the current and candidate partitions from the same viewpoints, their 3D geometric descriptions, and the interaction history to accept the candidate or retain the current partition. It then decides whether to continue or stop based on the selected partition. At the round limit, we record \mbox{STOP} for a reason other than budget exhaustion as \mbox{AGENT\_STOP} (Fig.~\ref{fig:supp-successive-updates}). A \mbox{CONTINUE} decision or a \mbox{STOP} with reason \mbox{budget\_exhausted} at that limit yields \mbox{BUDGET\_EXHAUSTED} (Fig.~\ref{fig:supp-replanning}). Such external truncations provide no \mbox{STOP} target during SFT (Sec.~\ref{sec:supp-supervised-fine-tuning}). Algorithm~\ref{alg:supp-inference} returns the final selected partition and termination type. We pass this partition to the B-rep reconstruction backend described in Sec.~\ref{sec:supp-brep-reconstruction}.

\begin{algorithm}[H]
\small
\hfuzz=0.1pt
\algrenewcommand\algorithmicindent{1em}
\algrenewcommand\algorithmiccomment[1]{\hspace{0.5em}{\footnotesize\(\triangleright\)\,\textit{#1}}}
\caption{Inference Procedure for BrepRevise}
\label{alg:supp-inference}
\textbf{Inputs.} Native triangle mesh \(\mathcal M\), initial coarse partition \(\mathcal P_0\), point-prompting policy \(\pi_{\mathrm G}\), frozen SFT policy \(\pi_{\mathrm S}\), frozen SAM3 model, and a maximum of \(T_{\max}=3\) refinement rounds.\par
\textbf{Outputs.} Final partition \(\mathcal P_T\) and termination type.\par
\textbf{Notation.} \(N\) denotes the unmarked normal maps rendered from the fixed viewpoints, and \(\Phi\) maps foreground pixels to native mesh triangles. \(O_{\mathrm{dec}}\) (abbreviated \(O\)) and \(O_{\mathrm{point}}\) denote the observations used for termination decisions and corrective point prompting, respectively. In step~\ref*{algstep:supp-initial-observe}, \(\BrepOp{Observe}\) may display base anchors derived from \(\mathcal P_0\) before any SAM3 query (Fig.~\ref{fig:supp-early-stop}).\par
\begin{algorithmic}[1]
  \State \(\mathcal P \gets \mathcal P_0,\quad H \gets \emptyset,\quad T \gets 0\)
  \State \(N,\Phi \gets \BrepOp{RenderFixedViews}(\mathcal M)\)
  \State \(O \gets \BrepOp{Observe}(\mathcal M,\mathcal P,N,\Phi)\)\label{algstep:supp-initial-observe}
  \State \(u,\mathit{reason} \gets \BrepOp{DecideContinue}(\pi_{\mathrm S},O,H,T_{\max}-T)\)
  \State \(H \gets \BrepOp{Append}(H,u,\mathit{reason})\)
  \While{\(u = \BrepAct{CONTINUE}\) \textbf{and} \(T<T_{\max}\)}
    \State \(B \gets \BrepOp{GenerateBaseAnchors}(\mathcal P,\Phi)\)
    \State \(O_{\mathrm{point}} \gets \BrepOp{MarkBaseAnchors}(O,B)\)
    \State \(A_{\mathrm{raw}} \gets \BrepOp{GenerateCorrectionAnchors}(\pi_{\mathrm G},O_{\mathrm{point}},H)\)
    \State \(A,\mathit{valid},\mathit{error} \gets \BrepOp{ValidateAndBind}(A_{\mathrm{raw}},\Phi)\)
    \If{\(\mathit{valid}\)} \Comment{Independent positive-point queries}
      \State \(Z \gets \BrepOp{ExecuteSAM3}(\mathrm{SAM3},N,B,A)\)
      \State \(\mathit{Masks} \gets \BrepOp{PixelwiseMaskCompetition}(Z)\)
      \State \(L \gets \BrepOp{BackProjectFuseAndComplete}(\mathcal M,\mathit{Masks},\Phi,\mathcal P)\)
      \State \(\mathcal E \gets \BrepOp{CurrentInstanceRegionsHitBy}(A,\mathcal P)\)
      \State \(\mathcal P_{\mathrm{candidate}} \gets \BrepOp{RegionConstrainedUpdate}(\mathcal P,L,\mathcal E)\)
      \State \(F \gets \BrepOp{Build3DFeedback}(\mathcal M,\mathcal P,\mathcal P_{\mathrm{candidate}},N,\Phi)\)
      \State \(c \gets \BrepOp{SelectPartition}(\pi_{\mathrm S},O_{\mathrm{point}},A,F,H)\)
      \If{\(c = \BrepAct{ACCEPT}\)}
        \State \(\mathcal P \gets \mathcal P_{\mathrm{candidate}}\)
      \EndIf \Comment{\(\BrepAct{KEEP}\) preserves \(\mathcal P\)}
      \State \(H \gets \BrepOp{Append}(H,O_{\mathrm{point}},A,F,c)\)
    \Else \Comment{Invalid anchors: skip execution and preserve \(\mathcal P\)}
      \State \(H \gets \BrepOp{Append}(H,O_{\mathrm{point}},A_{\mathrm{raw}},\)\newline
        \hspace*{\dimexpr\algorithmicindent*3\relax}\(\BrepAct{INVALID\_ACTION}(\mathit{error}))\)
    \EndIf
    \State \(T \gets T+1\)
    \Statex \hspace*{\algorithmicindent}\Comment{Assess the actually selected state, including at \(T_{\max}\)}
    \State \(O \gets \BrepOp{Observe}(\mathcal M,\mathcal P,N,\Phi)\)
    \State \(u,\mathit{reason} \gets \BrepOp{DecideContinue}(\pi_{\mathrm S},O,H,T_{\max}-T)\)
    \State \(H \gets \BrepOp{Append}(H,u,\mathit{reason})\)
  \EndWhile
  \If{\(T=T_{\max}\) \textbf{and} \((u = \BrepAct{CONTINUE}\) \textbf{or}\newline
      \hspace*{\algorithmicindent}\(\mathit{reason}=\BrepAct{budget\_exhausted})\)}
    \State \(\mathit{termination} \gets \BrepAct{BUDGET\_EXHAUSTED}\)
  \Else
    \State \(\mathit{termination} \gets \BrepAct{AGENT\_STOP}\)
  \EndIf
  \State \Return \(\mathcal P\) as \(\mathcal P_T\), \(\mathit{termination}\)
\end{algorithmic}
\end{algorithm}

\section{Interaction Trajectory Generation and SFT}
\label{sec:supp-trajectory-generation}

\subsection{Teacher-Guided Trajectory Construction}
\label{sec:supp-teacher-construction}
As shown in Fig.~\ref{fig:supp-teacher-trajectories}, GPT Astra starts from the initial coarse partition of a training mesh and uses the multimodal observations and interaction history to decide whether to stop immediately or propose corrective anchors. When it proposes anchors, Astra uses the resulting 3D execution feedback to select a partition and then decides whether to continue from that partition (Secs.~\ref{sec:supp-point-prompting}--\ref{sec:supp-execution-feedback}). Human annotators use face-level instance labels from the training mesh and offline evaluations of candidate partitions to verify point prompts, partition selections, and termination decisions. They add or adjust anchors in regions the teacher overlooks or misjudges. If an anchor's location or view changes, we rerun the affected query and regenerate the candidate partition. If verification changes the selected partition or the termination decision, we update the remainder of the trajectory from that state.

Once the reference actions are established, we make a separate call to GPT Astra to generate action explanations. To explain a point prompt, the teacher uses the pre-execution observations and the verified reference anchors. It explains partition selection using 3D execution feedback and the decision to continue or stop using the selected partition. Human annotators check each explanation against the reference action and the evidence available at that stage before saving it with the corresponding execution record.

\subsection{Supervised Fine-Tuning}
\label{sec:supp-supervised-fine-tuning}
We convert the verified trajectories into response-level training examples for the student model, \mbox{Qwen3-VL-8B-Instruct}. Each input contains only the multimodal observations and interaction history available at the current decision stage. The target response consists of the reviewed action explanation and the structured reference action. We use training ground truth, offline evaluation scores, and images overlaid with reference anchors only for trajectory annotation and exclude them from student inputs. We train with teacher forcing and compute the negative log-likelihood only over target response tokens. Failed actions and their tool feedback remain in the interaction history. Verified \mbox{KEEP} decisions and subsequent corrective actions can serve as supervision targets. We treat budget exhaustion as external truncation, with no \mbox{STOP} target for that event.

Cold-start SFT runs for 10 epochs and updates only the LoRA parameters in the language decoder. We select the checkpoint with the highest mean mIoU across validation objects, giving each object's final partition equal weight. We then merge the selected LoRA weights into the base model to obtain the frozen policy \(\pi_{\mathrm S}\) used for candidate selection and termination decisions. Table~\ref{tab:supp-training-settings} lists the remaining training settings.

\section{3D Execution-Guided Policy Optimization}
\label{sec:supp-policy-optimization}
\renewcommand{\theequation}{S\arabic{equation}}

\subsection{3D Execution Reward Formulation}
\label{sec:supp-execution-reward}

GRPO optimizes only the point-prompting policy. At each state eligible for point prompting, we sample \(G=4\) proposals. We execute each valid proposal independently from the same current partition \(\mathcal P_t\) using the same base anchors, following Secs.~\ref{sec:supp-point-prompting}--\ref{sec:supp-execution-feedback}. Before the frozen SFT selector chooses ACCEPT or KEEP, we use the resulting complete 3D candidate partition \(\widetilde{\mathcal P}_{t,i}\) to assign a single scalar reward to the entire set of corrective points in proposal \(i\). The training reference partition \(\mathcal P^\star\) is used only for scoring.

\noindent\textbf{Candidate partition quality.} Let \(K\) and \(M\) denote the numbers of instances in the reference partition \(\mathcal P^\star\) and the predicted partition \(\mathcal P\), respectively. We compute instance IoU by area on the native mesh triangles and use one-to-one Hungarian matching to maximize the sum of matched IoUs. Let \(q_k(\mathcal P)\) denote the matched IoU of reference instance \(k\), with \(q_k(\mathcal P)=0\) if the instance is unmatched. Partition quality is related to the per-object mIoU defined in Sec.~\ref{sec:supp-evaluation-metrics} by
\begin{equation}
  \begin{aligned}
    Q(\mathcal P,\mathcal P^\star)
      &= \frac{1}{\max(K,M)}\sum_{k=1}^{K} q_k(\mathcal P) \\
      &= \frac{K}{\max(K,M)}\,\mathrm{mIoU}_{\mathrm{obj}}(\mathcal P,\mathcal P^\star).
  \end{aligned}
  \label{eq:supp-quality}
\end{equation}

When \(M\le K\), \(Q\) equals the per-object mIoU. When \(M>K\), the factor \(K/M\) penalizes excess predicted instances, so a candidate's gain in \(Q\) can differ from its gain in mIoU.

\noindent\textbf{Proposal reward and closed-loop evaluation.} Equation~(4) in the main paper defines the proposal reward by subtracting the instance degradation penalty and the query cost from the candidate partition's quality gain \(\Delta Q_i\),
\begin{equation}
  R_i =
  \underbrace{
    Q(\widetilde{\mathcal P}_{t,i},\mathcal P^\star)
    - Q(\mathcal P_t,\mathcal P^\star)
  }_{\Delta Q_i}
  - D_i - 0.02\,\frac{n_i}{K}.
  \label{eq:supp-reward}
\end{equation}
To compute \(D_i\), we weight each reference instance's decrease in matched IoU by its pre-execution matched IoU and average over all \(K\) reference instances. Instances whose matched IoU stays the same or increases contribute zero. The count \(n_i\) includes only the additional corrective point queries actually executed. These queries incur a cost even if the selector subsequently chooses \mbox{KEEP}. Since both the degradation penalty and the query cost are nonnegative, \(R_i>0\) implies \(\Delta Q_i>0\).

GRPO computes the reward from the candidate partition produced in a single round. Under the evaluation protocol in Sec.~\ref{sec:supp-evaluation-metrics}, the net change in mIoU from an object's initial partition to its final partition equals the sum of the mIoU changes across accepted updates, each measured relative to the current partition in that round. A \mbox{KEEP} decision contributes zero to that round's mIoU change. In Table~2 of the main paper, configurations C and D share the same frozen SFT policy for candidate selection and termination. Starting from the same coarse partition for each object, C and D achieve final mIoU gains of 13.57 and 15.71 percentage points, respectively. With its point-prompting policy optimized by GRPO, D outperforms C on the final selected partitions by 2.14 percentage points in mIoU and 3.44 percentage points in instance F1.

\subsection{GRPO-Based Point-Prompt Optimization}
\label{sec:supp-grpo-training}

\begin{table}[tbp]
  \centering
  \caption{Training settings for cold-start SFT and point-prompt optimization with GRPO.}
  \label{tab:supp-training-settings}
  \footnotesize
  \setlength{\tabcolsep}{3pt}
  \begin{tabular}{@{\hspace{2pt}}lcc@{\hspace{2pt}}}
    \toprule
    \textbf{Setting} & \textbf{SFT} & \textbf{GRPO} \\
    \midrule
    \textbf{Decoder LoRA targets} & Q/K/V/O + FFN & Q/K/V/O \\
    {\bfseries\boldmath LoRA (\(r,\alpha\), dropout)} & 16, 32, 0.05 & 16, 32, 0 \\
    \textbf{Learning rate} & \(2 \times 10^{-5}\) & \(10^{-6}\) \\
    \textbf{Schedule / warmup} & Cosine / 10\% linear & Constant / none \\
    \textbf{Batch per update} & 64 responses & 8 states (32 proposals) \\
    \textbf{Weight decay} & 0 & 0.01 \\
    \textbf{Epochs} & 10 & 12 \\
    \bottomrule
  \end{tabular}
\end{table}

\noindent\textbf{Proposal sampling.} We add a dedicated LoRA adapter for point prompting to the frozen SFT policy \(\pi_{\mathrm S}\) and update only the adapter. The frozen policy handles candidate selection and termination decisions. We draw training states \(h_t\) from verified interaction trajectories. For each state with a \mbox{CONTINUE} decision and remaining interaction budget, we sample \(G=4\) proposals online from the sampling policy \(\pi_{\mathrm{old}}\). At inference, the model's earlier point prompts and partition choices determine subsequent states.

Each proposal must specify 1--12 new positive points, with at most four per view. Valid proposals receive the execution reward \(s_i=R_i\) defined in Sec.~\ref{sec:supp-execution-reward}. We assign invalid actions \(s_i=-3\) without issuing a tool query. The within-group relative advantage is
\begin{equation}
  \widehat A_i=\frac{s_i-\bar s}{\sigma_s+10^{-6}},
  \label{eq:supp-advantage}
\end{equation}
where \(\bar s\) and \(\sigma_s\) are the mean and sample standard deviation of the scores within the group, respectively.

\noindent\textbf{Policy optimization.} For the \(\ell\)-th generated token in response \(y_i\), the importance ratio of the current policy to the sampling policy is
\begin{equation}
  \rho_{i\ell} =\frac{\pi_\theta(y_{i,\ell}\mid h_t,y_{i,<\ell})} {\pi_{\mathrm{old}}(y_{i,\ell}\mid h_t,y_{i,<\ell})}.
  \label{eq:supp-ratio}
\end{equation}

Let \(\rho^c_{i\ell}=\operatorname{clip}(\rho_{i\ell},1-\epsilon,1+\epsilon)\). Using the frozen SFT policy as the reference, we maximize the token-level GRPO objective
\begin{equation}
  \begin{aligned}
    &\mathcal J_{\mathrm{GRPO}}(\theta)
       = \mathbb E\Biggl[\frac{1}{G}\sum_{i=1}^{G}
          \frac{1}{L_i}\sum_{\ell=1}^{L_i} \\
    &\qquad\quad \bigl(\min\{\rho_{i\ell}\widehat A_i,\rho^c_{i\ell}\widehat A_i\}
          -\beta\widehat d_{i\ell}\bigr)\Biggr],
  \end{aligned}
  \label{eq:supp-objective}
\end{equation}
where \(\epsilon=0.2\), \(\beta=0.01\), and \(L_i\) is the number of generated tokens in response \(y_i\). We approximate the KL penalty by \(\widehat d_{i\ell}=\min\{10,e^{u_{i\ell}}-u_{i\ell}-1\}\). To compute \(u_{i\ell}\), we subtract the current policy's log probability of the generated token from the reference policy's log probability of the same token and clip the difference to \([-20,20]\). Only generated tokens contribute to the loss, and all tokens in a response share the same proposal-level advantage. This advantage is computed from the current round's scores. Improvements in later rounds do not contribute to the advantage assigned to an earlier proposal.

\noindent\textbf{Training configuration.} Each sampling batch contains 16 states and 64 proposals generated with a single snapshot of the sampling policy. We split each batch by state into two optimization batches of eight states each. We train for 12 epochs and select the checkpoint with the highest validation mIoU, computed on each object's final partition and averaged with equal weight across objects. Table~\ref{tab:supp-training-settings} lists the remaining hyperparameters.

\section{B-rep Reconstruction and Evaluation}
\label{sec:supp-reconstruction-evaluation}

\subsection{B-reps from Surface Instances}
\label{sec:supp-brep-reconstruction}

Given the final partition \(\mathcal P_T\), we sample points within each surface instance in proportion to native triangle area and use their positions and normals to fit planes, cylinders, spheres, cones, and tori. We evaluate candidate fits using point-to-surface distance, normal error, and inlier fraction. When candidates have similar scores, we select among them using a predefined priority order over surface types. If no analytic fit meets the criteria, we fit a free-form surface using the implicit neural representation from Point2CAD and interpolate samples from its parameter domain with a B-spline surface. We then hold the supporting surface parameters fixed and use geometric consistency and mesh adjacency to refine triangle assignments near instance boundaries.

Using the updated instance adjacency, we intersect neighboring supporting surfaces and use boundary chains from the source mesh partition to identify valid segments of the intersection curves. When intersection points are ambiguous or unstable, we estimate shared vertices using local geometric directions and surface residuals. We construct trimmed faces from the shared edges and vertices, perform topological cleanup, and sew the faces into an explicit B-rep for export in STEP format.

\subsection{Baselines and Input Adaptation}
\label{sec:supp-baseline-inputs}

We construct the inputs to all three baselines from the mesh to be reconstructed. Reference instance labels and CAD topology are used only for evaluation. For Table~\ref{tab:supp-native-segmentation}, BrepRevise directly predicts an instance label for each native mesh triangle. For each baseline, we assign each triangle the predicted instance label at the point closest to its centroid in the source mesh coordinate system. We find this point in SED-Net's input point cloud, on NVDNet's predicted surface mesh, or on DualBrep's decoded mesh.

We sample surface points with normals by selecting triangles in proportion to their areas. SED-Net + Point2CAD uses 10,000 points per object, and the point cloud autoencoding branch of DualBrep uses 32,768. For reconstruction evaluation, we use the surfaces that Point2CAD fits and trims for the predicted instances, together with their intersection curves. For DualBrep, we evaluate its output STEP model directly.

NVDNet extracts surfaces from distance and direction fields on a \(256^3\) grid. After normalizing the diagonal of the input mesh's bounding box to 2, we leave a triangle unassigned during segmentation evaluation if its centroid lies more than \(0.01\) from the nearest predicted surface. For reconstruction, we fill any missing labels from the nearest predicted surface and pass the completed partition to the same reconstruction backend used for BrepRevise (Sec.~\ref{sec:supp-brep-reconstruction}). The symbol \(\ddagger\) in Table~1 of the main paper denotes this shared backend.

\subsection{Evaluation Metrics and Aggregation}
\label{sec:supp-evaluation-metrics}

\noindent\textbf{Surface instance segmentation.} In Table~1 of the main paper, we evaluate NVDNet, DualBrep, and BrepRevise on the native mesh triangles of the same test objects using the same scoring protocol. Only SED-Net + Point2CAD is evaluated on its input points, with instance IoU computed from point counts. Its mIoU and instance F1 are 56.90\% and 60.08\%, respectively. For Table~\ref{tab:supp-native-segmentation}, we transfer SED-Net's original per-point predictions to the native triangles as described in Sec.~\ref{sec:supp-baseline-inputs} and recompute both metrics on this common evaluation domain.

\begin{table}[tbp]
  \centering
  \caption{Surface instance segmentation on the native triangles of the input mesh. All four methods are evaluated on the same test objects using area-weighted instance IoU. We report object-level macro averages of mIoU and instance F1. \textbf{Bold} and \underline{underlined} values indicate the best and second-best scores, respectively.}
  \label{tab:supp-native-segmentation}
  \small
  \setlength{\tabcolsep}{6pt}
  \begin{tabular}{@{\hspace{2pt}}lcc@{\hspace{2pt}}}
    \toprule
    \textbf{Method} & \textbf{mIoU (\%)}\,\(\uparrow\) & \textbf{F1 (\%)}\,\(\uparrow\) \\
    \midrule
    SED-Net + Point2CAD & 53.26 & 55.89 \\
    NVDNet              & 74.81 & 67.13 \\
    DualBrep            & \underline{76.86} & \underline{72.10} \\
    \midrule
    BrepRevise          & \textbf{81.57} & \textbf{78.49} \\
    \bottomrule
  \end{tabular}
\end{table}

On the native triangles, instance IoU is the ratio of intersection area to union area. The area of each unassigned triangle contributes to the union for its corresponding reference instance. To compute per-object mIoU, we use one-to-one Hungarian matching to maximize the sum of matched IoUs, then divide this sum by the total number of reference instances. Unmatched reference instances contribute zero. For instance F1, a predicted--reference instance pair counts as a true positive if its IoU is strictly greater than \(0.5\). We average both metrics across objects with equal weight per object.

\Needspace{3\baselineskip}
\noindent\textbf{B-rep reconstruction.} We restrict the three reconstruction metrics in Table~1 to test objects with independent CAD references. We normalize distances by the diagonal length of the source mesh's bounding box. For each prediction and its independent CAD reference, we sample 50,000 points on trimmed faces in proportion to area and 50,000 on physical edges in proportion to arc length. We count shared edges once and exclude degenerate edges and periodic parameter seams. For both surface and edge Chamfer distances (\(\mathrm{CD}_S\) and \(\mathrm{CD}_E\)), we compute the mean unsquared Euclidean nearest-neighbor distance in each direction and average the two means. Each CD is an unweighted mean over objects for which both models contain evaluable geometry of the corresponding type. Partial reconstructions contribute whenever this condition holds.

For face--edge incidence F1, we sample 128 points per entity. Following DualBrep, we match faces and edges separately by Hungarian assignment using symmetric Chamfer distance, retaining matches with normalized distance strictly below \(0.1\). A predicted incidence is a true positive if its matched face and edge are incident in the reference. All other predicted incidences are false positives, and missed reference incidences are false negatives. We average F1 across objects with equal weight. A confirmed reconstruction failure with no topology receives zero F1 if the reference contains incidences. For each applicable method, Table~\ref{tab:supp-brep-validity} reports the percentage of all reconstruction test objects that yield a valid B-rep, with confirmed failures included in the denominator. We count a reconstruction as valid if its exported STEP file can be reopened and the resulting shape is a watertight solid that passes Open CASCADE's \texttt{BRepCheck\_Analyzer} validity check.

\begin{table}[!htb]
  \centering
  \caption{B-rep validity rates on the reconstruction test set.}
  \label{tab:supp-brep-validity}
  \small
  \setlength{\tabcolsep}{8pt}
  \begin{tabular}{@{\hspace{2pt}}lc@{\hspace{2pt}}}
    \toprule
    \textbf{Method} & \textbf{Valid B-rep rate (\%)}\,\(\uparrow\) \\
    \midrule
    SED-Net + Point2CAD & N/A \\
    NVDNet              & 61.73 \\
    DualBrep            & \underline{72.52} \\
    \midrule
    BrepRevise (ours)   & \textbf{78.12} \\
    \bottomrule
  \end{tabular}
\end{table}

\section{Additional Ablations and Analyses}
\label{sec:supp-additional-ablations}

\subsection{Non-Agentic SAM3 Refinement\texorpdfstring{\protect\newline}{ }of the Coarse Partition}
\label{sec:supp-non-agentic-refinement}
We render the initial coarse partition from 12 fixed viewpoints. For each visible instance in each view, we select the interior pixel farthest from its projected boundary as the base anchor. The non-agentic baseline passes the anchor coordinates and corresponding normal maps directly to SAM3, whose weights are frozen after fine-tuning. After within-view mask competition and cross-view fusion, native mesh triangles with valid votes receive the fused labels. All other triangles retain their coarse instance assignments.

As shown in Table~\ref{tab:supp-agent-refinement}, directly adopting the fused partition yields an mIoU of 63.47\% and an instance F1 of 59.23\%, down 2.39 and 3.88 percentage points, respectively, from the initial coarse partition. Overlapping masks from different anchors may leave a single surface split across multiple instances after fusion. Starting from the same coarse partition and using the same SAM3 model, the base agent~(B) can add corrective anchors, select a partition using 3D execution feedback, and decide whether to continue refinement. With this closed-loop refinement, the base agent reaches 68.12\% mIoU and 66.79\% instance F1, improving on the fixed-anchor baseline by 4.65 and 7.56 percentage points, respectively.

\begin{table}[!htb]
  \centering
  \caption{Comparison of non-agentic and agent-driven surface instance refinement. All configurations start from the same coarse partition. Following Sec.~\ref{sec:supp-evaluation-metrics}, we compute mIoU and instance F1 for each object and report the unweighted mean across objects for each metric. The best and second-best values are \textbf{bold} and \underline{underlined}, respectively.}
  \label{tab:supp-agent-refinement}
  \footnotesize
  \begin{tabular}{@{\hspace{2pt}}l@{\hspace{5pt}}l@{\hspace{5pt}}c@{\hspace{8pt}}c@{\hspace{2pt}}}
    \toprule
    \textbf{Variant} & Point prompts & \textbf{mIoU (\%)}\,\(\uparrow\) & \textbf{F1 (\%)}\,\(\uparrow\) \\
    \midrule
    Coarse (A) & None & 65.86 & 63.11 \\
    Coarse + SAM3 & Base & 63.47 & 59.23 \\
    Agent + SAM3 (B) & Base + corrective & \underline{68.12} & \underline{66.79} \\
    \midrule
    BrepRevise (D) & Base + corrective & \textbf{81.57} & \textbf{78.49} \\
    \bottomrule
  \end{tabular}
\end{table}

\subsection{Candidate Selection and\texorpdfstring{\protect\newline}{ }Multi-Round Refinement}
\label{sec:supp-candidate-selection}

In Fig.~5 of the main paper, we compare three strategies for the \mbox{ACCEPT/KEEP} decision while holding the point-prompting policy, tool execution pipeline, and interaction budget fixed. The strategies use a geometric rule, 2D feedback, and 3D feedback, respectively. The geometric selector uses a normal dispersion heuristic with a connectivity constraint. For instance \(k\), we define normal dispersion as \(d_k = 1 - \lVert\bar{\mathbf n}_k\rVert_2\), where \(\bar{\mathbf n}_k\) is the area-weighted mean of the unit normals of its triangles. The selector accepts a candidate when it reduces the mean dispersion, weighted by instance area, by more than \(10^{-6}\) relative to the current partition without increasing the number of excess connected components. This criterion can favor splitting a continuous surface into smaller instances.

Both variants construct their respective candidate partitions as described in Sec.~\ref{sec:supp-execution-feedback} and use the same frozen SFT selector for \mbox{ACCEPT/KEEP} decisions. In the 2D variant, candidate feedback consists only of the SAM3 masks and pixel statistics from each view before fusion. The 3D variant presents side-by-side renderings of the current partition and the complete candidate produced by the region-constrained update, with both rendered from the same viewpoints. It also provides mesh-level statistics of the candidate, including instance connectivity and the distribution of instance areas, to help the selector assess whether a local correction fragments an instance.

Each variant continues refinement from its selected partition. For objects that stop early, we use the final partition in subsequent round evaluations. At round~3, the 3D variant outperforms the 2D variant by 2.34 percentage points in mIoU and 3.13 percentage points in instance F1. Because the feedback differs in both content and presentation, these gaps reflect the final partition quality achieved along each variant's own selection and stopping trajectory.

Figure~\ref{fig:supp-replanning} shows a case in which BrepRevise selects \mbox{KEEP} in two consecutive rounds. Offline evaluation gives the two candidates mIoU scores of 73.67\% and 78.26\%, both below the 81.33\% of the retained partition. In the third round, BrepRevise proposes new corrective points and accepts a candidate with an mIoU of 95.97\%.

\onecolumn

\section{Additional Qualitative Results}
\label{sec:supp-qualitative-results}

\subsection{Representative Interaction Trajectories}
\label{sec:supp-representative-trajectories}
\begin{figure}[p]
  \centering
  \includegraphics[width=\textwidth]{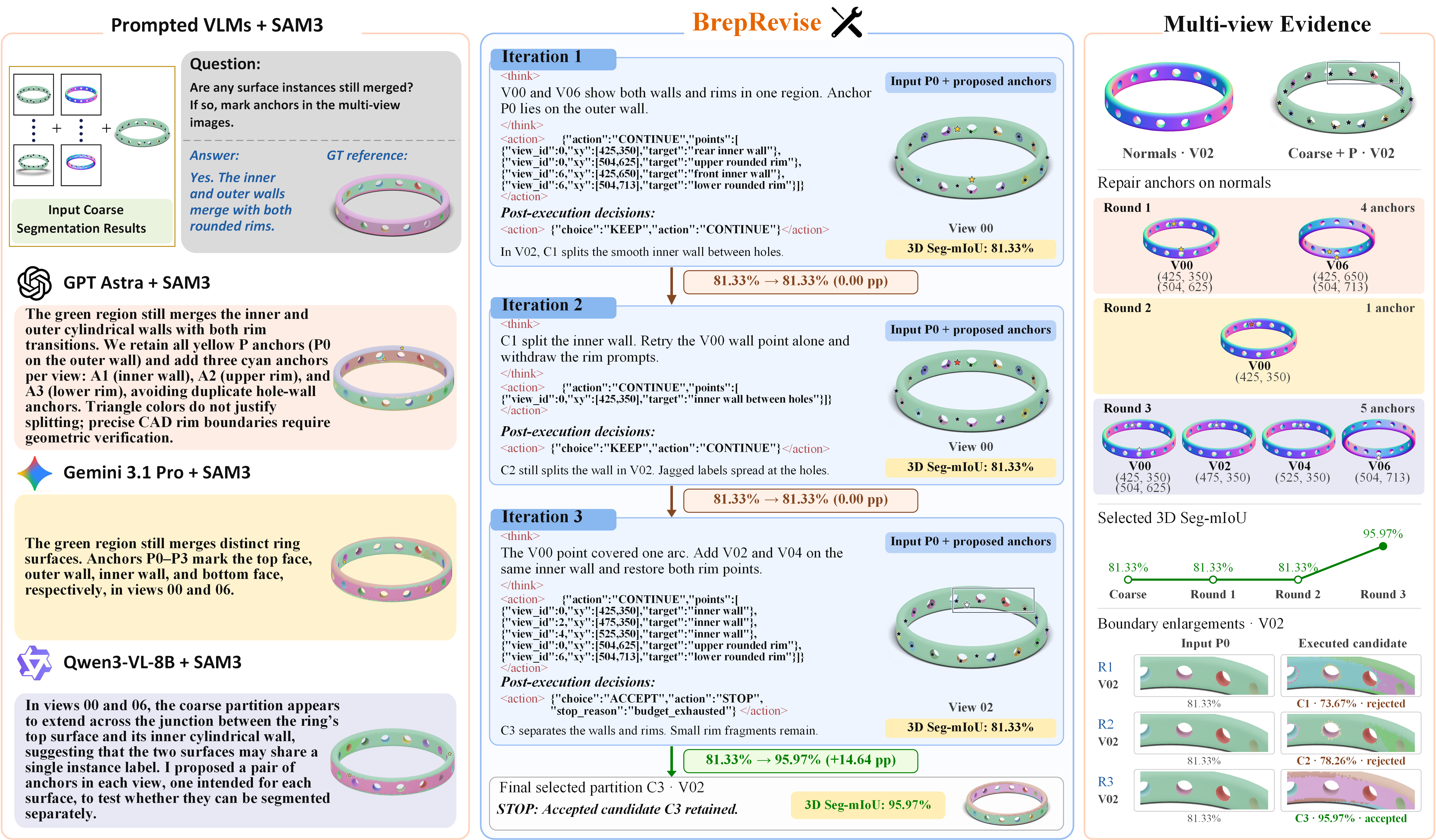}
  \caption{Candidate rejection and replanning by BrepRevise. BrepRevise rejects two successive candidate partitions that disrupt existing surface instances. It then proposes new corrective points across views and accepts the resulting candidate, raising 3D Seg-mIoU from 81.33\% to 95.97\%. The interaction ends at the three-round limit.}
  \label{fig:supp-replanning}
\end{figure}

\begin{figure}[p]
  \centering
  \includegraphics[width=\textwidth]{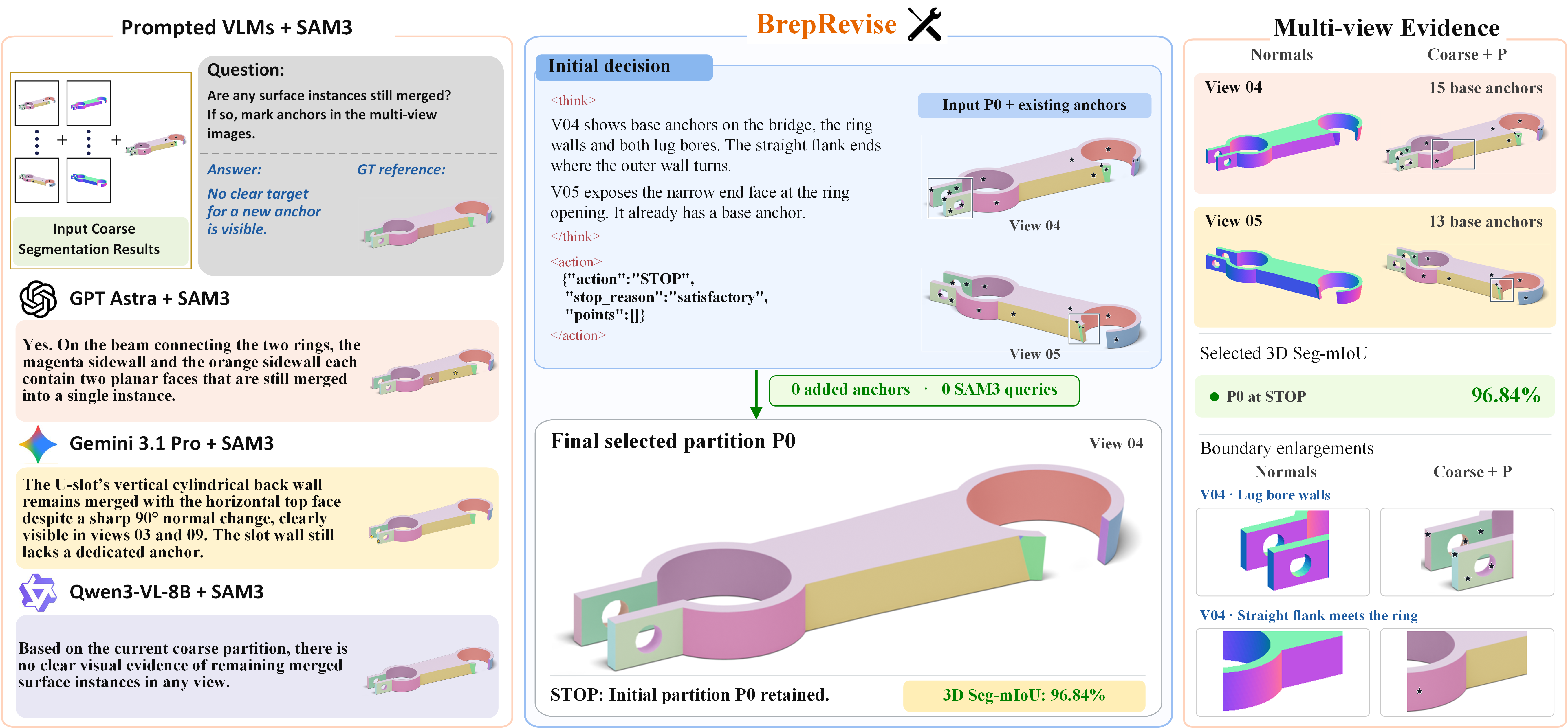}
  \caption{Autonomous termination before the first SAM3 query. Finding no clear target for refinement, BrepRevise outputs STOP without proposing additional points or querying SAM3. It retains the initial partition with a 3D Seg-mIoU of 96.84\%.}
  \label{fig:supp-early-stop}
\end{figure}

Figures~\ref{fig:supp-successive-updates}--\ref{fig:supp-early-stop} show BrepRevise's inference trajectories for three objects from our ABC test set, illustrating the three interaction patterns in Fig.~2(c) of the main paper. BrepRevise accepts successive partition updates before stopping autonomously (Fig.~\ref{fig:supp-successive-updates}), proposes new corrective points after rejecting a candidate partition (Fig.~\ref{fig:supp-replanning}), and stops before issuing its first SAM3 query (Fig.~\ref{fig:supp-early-stop}). Ground-truth partitions and evaluation scores are presented solely for offline analysis and are not provided to the agent during inference.

\begingroup
\smallskip
\noindent\begin{minipage}{\textwidth}
  \captionsetup{type=figure}
  \centering
  \includegraphics[width=\textwidth]{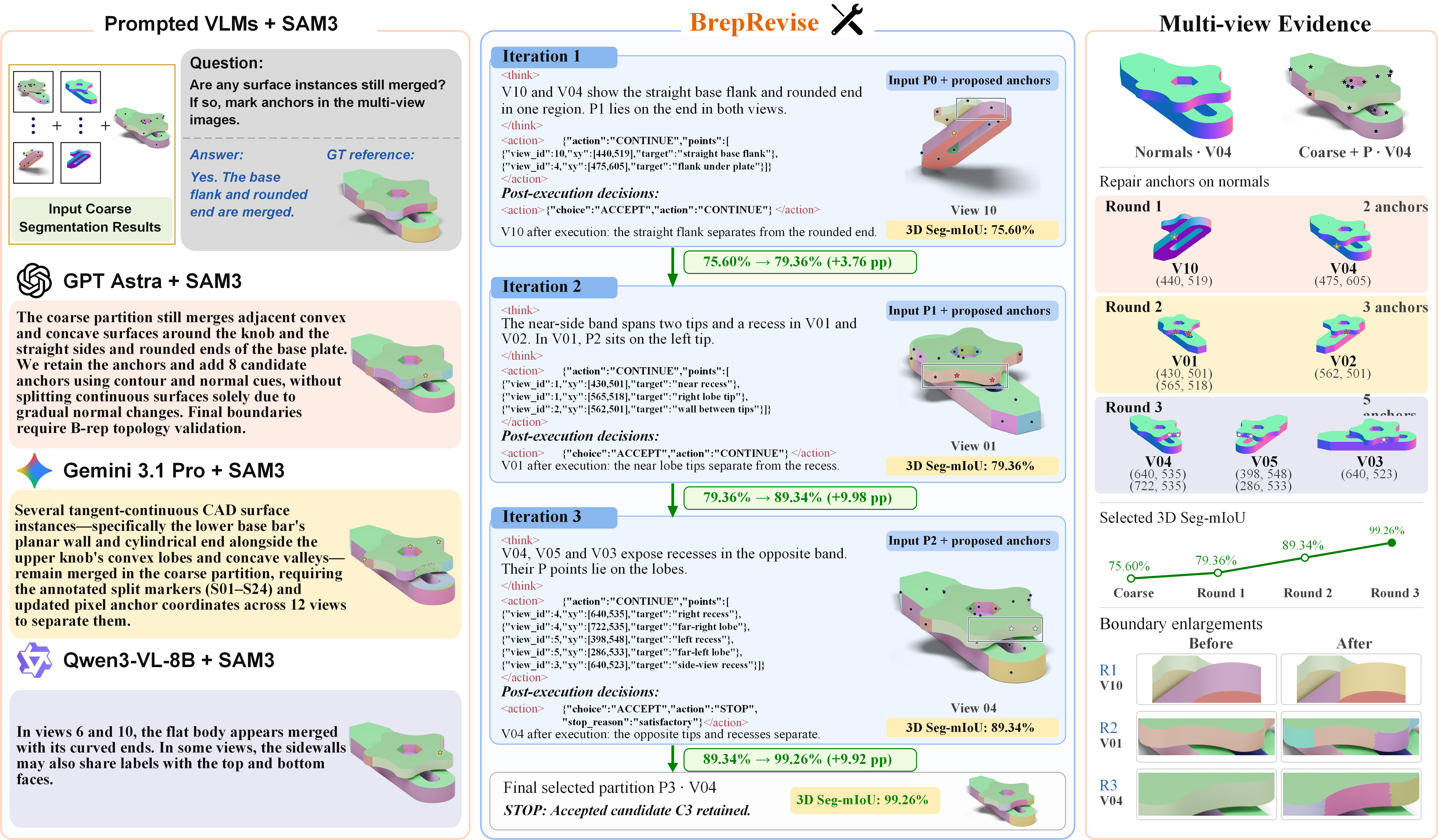}
  \caption{Progressive surface instance refinement by BrepRevise. BrepRevise accepts three successive updates that progressively correct surface instance assignments, raising 3D Seg-mIoU from 75.60\% to 99.26\% before the agent stops autonomously. The figure also shows multi-view evidence, outputs from prompted vision--language models for comparison, and offline evaluation results.}
  \label{fig:supp-successive-updates}
\end{minipage}\par
\endgroup

\clearpage

\clearpage

\subsection{Additional B-rep Reconstruction Results}
\label{sec:supp-qualitative-reconstructions}
\begin{figure}[!ht]
  \centering
  \includegraphics[width=\textwidth]{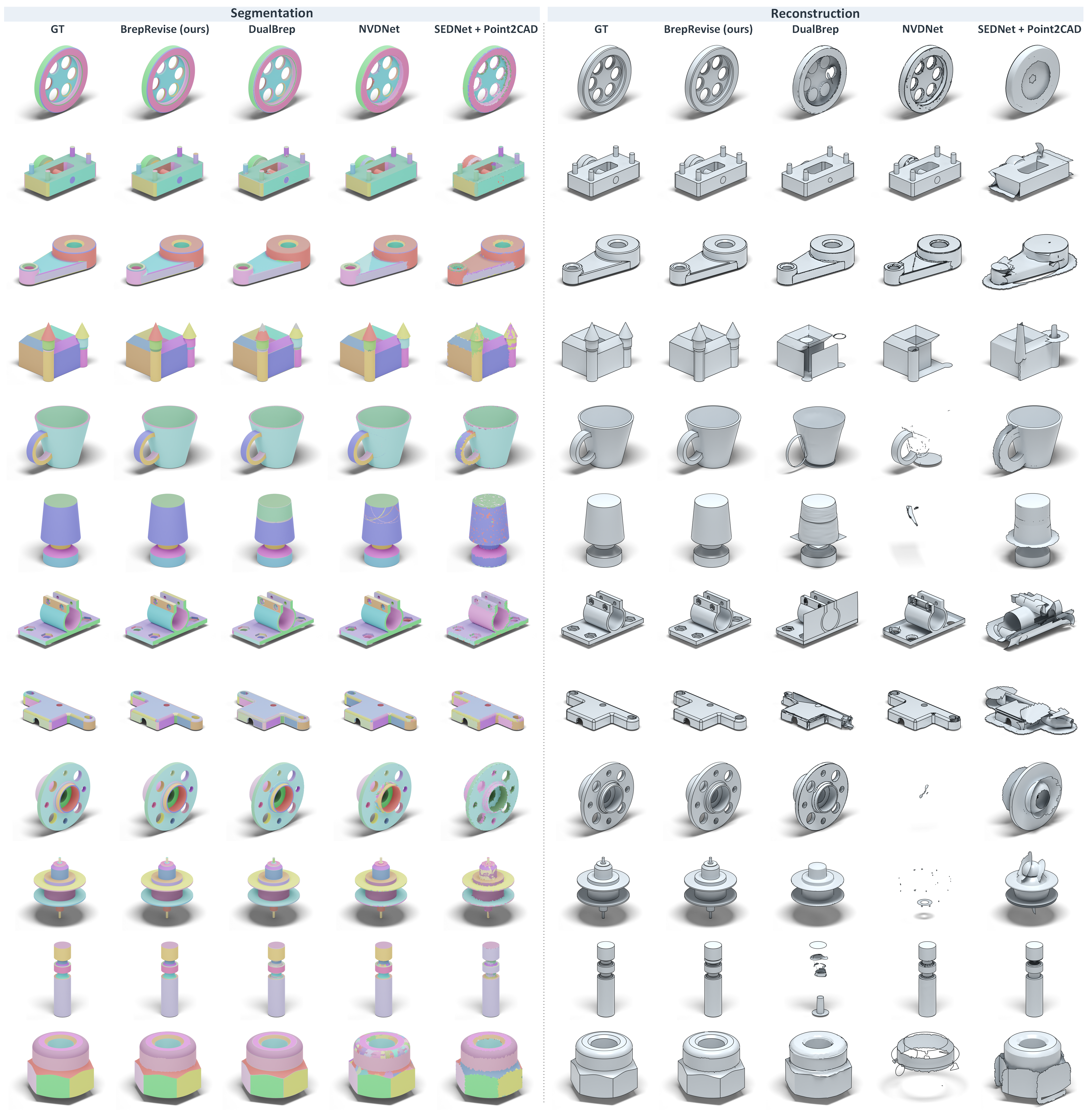}
  \caption{Surface instance segmentation and reconstruction results across methods. The left panel shows surface instance partitions. The right panel shows the geometry produced by each method, including fitted surfaces and partial reconstructions.}
  \label{fig:supp-comparison-gallery}
\end{figure}

\begin{figure}[p]
  \centering
  \includegraphics[width=\textwidth]{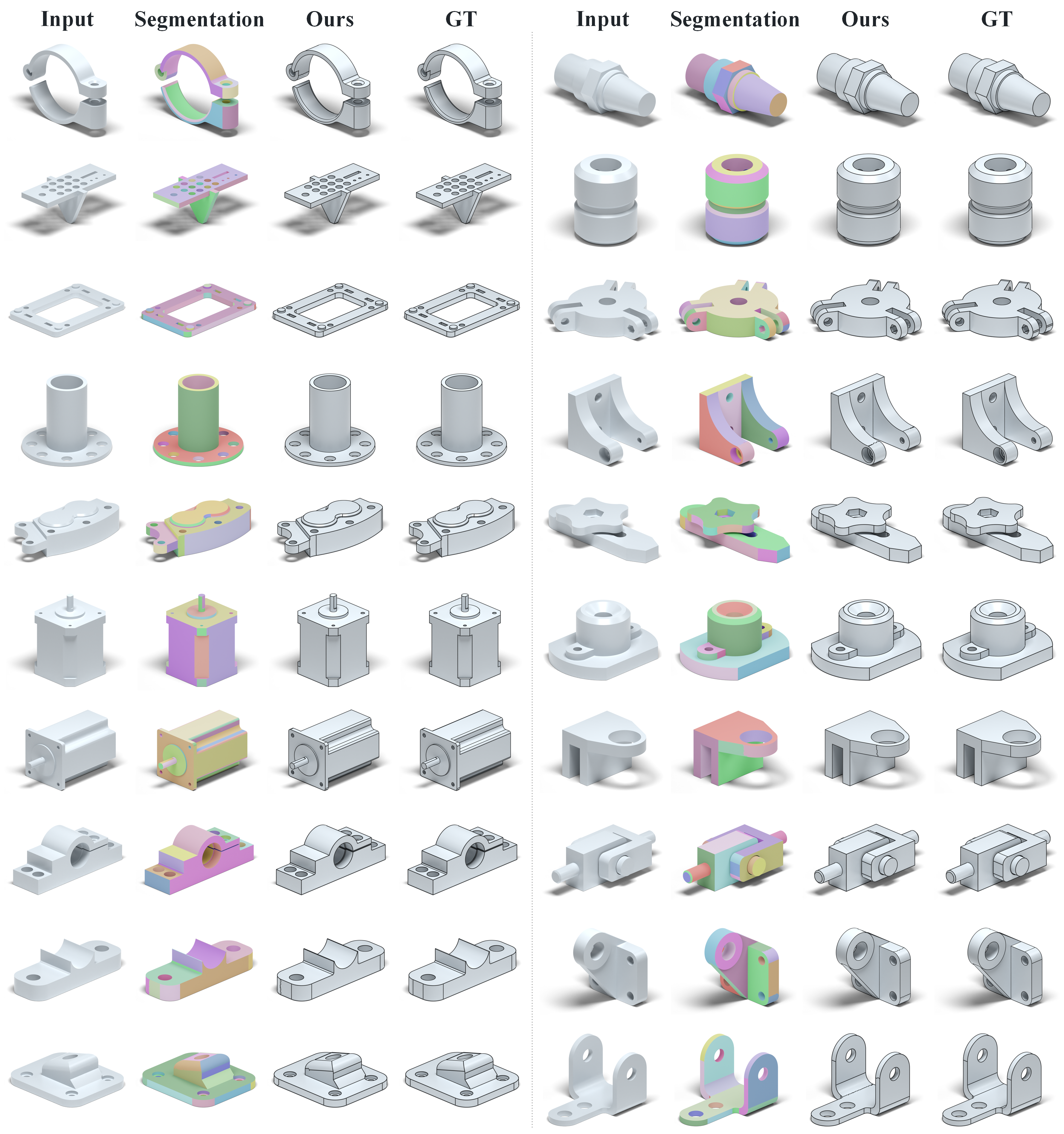}
  \caption{Additional segmentation and reconstruction results for BrepRevise. From left to right, each group shows the input mesh, the predicted surface instance partition, the exported geometry, and the ground-truth B-rep.}
  \label{fig:supp-reconstruction-gallery}
\end{figure}

Figure~\ref{fig:supp-comparison-gallery} compares BrepRevise with three baselines on surface instance segmentation and B-rep reconstruction across 12 CAD objects. For each of 20 objects, Fig.~\ref{fig:supp-reconstruction-gallery} shows the input mesh, BrepRevise's final surface instance partition, the exported geometry, and the reference B-rep.

\clearpage

\twocolumn